\documentclass[11pt]{article}

\usepackage[preprint]{neurips_2024}

\usepackage[T1]{fontenc}
\usepackage{amsmath,amssymb}
\usepackage{booktabs}
\usepackage{graphicx}
\usepackage[hidelinks]{hyperref}
\usepackage{microtype}
\usepackage{float}
\usepackage{needspace}
\usepackage{pgfplots}
\pgfplotsset{compat=1.18}
\usepgfplotslibrary{groupplots}
\usepackage[font=small,labelfont=bf]{caption}
\usepackage{algorithm}
\usepackage{algpseudocode}
\usepackage{bbm}
\usepackage{amsthm}
\theoremstyle{plain}

\newtheorem{proposition}{Proposition}

\title{Merging RL Experts: Skills Add, Drifts Compound}
\author{Fadhel Ayed, Tomas Huttebraucker, Mohamed Sana, Nicola Piovesan, Antonio De Domenico\\
Paris Research Center, Huawei Technologies, Boulogne-Billancourt, France\\}
\date{}
\begin{document}
\maketitle
\vspace{-2.3em}
\begin{abstract}
Merging the weights of independently trained reinforcement-learning (RL) experts offers a cost-effective alternative to joint multi-domain training, but its effects on the resulting model remain poorly understood. We investigate two distinct properties of a merge: how well it retains the specialized capabilities of each expert and how much it changes the predictions of the base model on general-domain inputs, which we call \textit{drift}. We find that directly adding expert updates largely preserves their skills but produces superadditive drift: the merged model exhibits 1.21 to 1.97 times the sum of the individual experts' KL divergences from the base model. We further show that this drift is concentrated in a small set of parameter coordinates that are highly sensitive under the base model and largely shared across experts. This observation motivates a simple intervention: reverting these coordinates to their base values while retaining the remaining expert updates at full strength. Across multiple model families and expert domains, this selective reversion reduces drift by 60 to 80\%, consistently outperforming uniform scaling at equal parameter displacement while largely preserving the capabilities gained through merging.
To support reproducibility, we release two new telecommunications datasets together with the RL-trained telecom experts used in this study.
\end{abstract}

\section{Introduction}

Developing language models that perform well across diverse domains requires combining specialized capabilities without sacrificing the underlying model's general-purpose abilities. Recent advances in reinforcement learning (RL) have made it increasingly attractive to develop these capabilities through specialized training. Rather than training a single model across all domains, experts can be optimized independently from a common base model, allowing different objectives, data sources, and training procedures to be developed in parallel. This modular approach has been adopted in recent frontier-model training pipelines, including DeepSeek-V4, Kimi K3, and MiniMax M4, which train specialized policies before consolidating their capabilities into a general-purpose model \citep{deepseek2026v4,kimi2026k3,minimax2026m4}.

The challenge then is to combine these capabilities into a single model. One approach is to distill the experts' behavior into a student model. Recent multi-teacher on-policy distillation methods achieve this by training the student against specialist teachers on its own generated trajectories \citep{mopd,wu2026fusion}. However, these methods require an additional training stage and introduce practical challenges in expert routing, balancing the training mixture, and stabilizing optimization across heterogeneous specialists \citep{minimax2026m4}. An alternative is \emph{model merging}, which combines the parameter updates learned by independently trained experts \citep{matena2022fisher,ilharco2023task,yadav2023ties}. Merging is particularly attractive for its simplicity: it requires no additional training, combines existing experts directly in parameter space, and allows their updates to be reused as new capabilities become available.

Despite these advantages, two questions remain unresolved. First, the literature reports contrasting results on whether merging preserves the experts' specialized capabilities, with some studies finding limited interference and others reporting substantial degradation \citep{wang2026mix,yuan2026ram,sun2026resmerge}. Second, directly manipulating the weights offers no explicit control over the resulting model's behavior outside the experts' domains. Preserving previously acquired capabilities when introducing new ones is a longstanding challenge in model adaptation, as illustrated by catastrophic forgetting \citep{kirkpatrick2017overcoming,shenfeld2025razor}. Yet even when merging successfully combines specialized capabilities, its broader effects on the base model's behavior remain poorly understood.

We investigate these two questions by distinguishing two properties of a merge. The first is \emph{skill retention}: how well the resulting model preserves the capabilities acquired by each expert. The second is the change in the base model's predictions on general-domain inputs, which we call \emph{drift} and quantify through KL divergence between the base and merged models' predictive distributions. Evaluating a merge, therefore, requires considering not only which specialist capabilities it retains but also how much it changes the model beyond them. We find that directly adding RL-trained expert updates largely preserves their specialized capabilities but causes drift to compound superadditively: the merged model exhibits greater drift than the sum induced by the experts individually. This occurs even when their parameter updates are nearly orthogonal, showing that orthogonality in parameter space does not guarantee additive changes in model predictions.

A common approach to controlling the effects of merging is to average or scale down expert updates \citep{ilharco2023task,yadav2023ties,hitit2026systematic}. While this can reduce drift, it also attenuates the updates responsible for the experts' specialized capabilities. Our analysis suggests this global compromise is unnecessary: a small subset of parameter coordinates to which the base model is particularly sensitive accounts for a disproportionate share of the predicted drift. Moreover, these sensitive coordinates are largely shared across expert domains. This motivates an alternative to uniform scaling: revert the updates on these coordinates to their base-model values while retaining the remaining expert updates at full strength. We derive a simple criterion to predict when selective reversion should outperform uniform scaling at equal parameter displacement and test it against measured drift. Across different model families and expert domains, selective reversion reduces measured drift by 60--80\%, consistently outperforming uniform scaling at equal displacement while largely preserving specialist capabilities.

Our contributions are:
\begin{itemize}
    \item We distinguish specialist skill retention from drift in RL-expert merging. We show that directly adding expert updates largely preserves their capabilities, while drift compounds superadditively, including when updates are nearly orthogonal.

    \item We analyze the distribution of drift across parameter coordinates and find that a small set of base-sensitive coordinates accounts for a disproportionate share of the predicted change in model behavior. We derive a criterion for when reverting these coordinates should outperform uniform scaling.

    \item We validate selective reversion across model families and expert domains, showing that it reduces measured drift by 60--80\% and consistently outperforms uniform scaling at equal parameter displacement, while largely preserving specialist capabilities.

    \item We release two new telecommunications datasets, CloudCore and DataCom, together with the six RL-trained telecom experts and the evaluation code used in this study, providing a public testbed for studying expert consolidation beyond standard math and code domains.
\end{itemize}

\section{Expert skills add, but their drift compounds}
\label{sec:add}

\paragraph{Model merging.}
Let $\theta_0$ denote the parameters of a base language model and $\theta_i$ those of an expert independently trained on domain $i$. We define the expert update as $\Delta_i=\theta_i-\theta_0$. Given $M$ experts, task arithmetic \citep{ilharco2023task} combines their updates as
\begin{equation}
    \theta(\lambda)=\theta_0+\lambda\sum_{i=1}^{M}\Delta_i,
    \label{eq:task_arithmetic}
\end{equation}
where $\lambda$ controls the strength of the combined update. Two natural choices are expert averaging ($\lambda=1/M$) and full-strength addition ($\lambda=1$). Intermediate values allow experts' contributions to be adjusted without further training.

\paragraph{Experimental setting.}
We study independently RL-trained experts across four model settings spanning two model families and three expert suites. LLM-Fusion \citep{wu2026fusion} comprises five experts trained from Qwen3-4B-Instruct-2507, specializing in mathematics, science, coding, instruction following, and agentic tasks. Our telecom suites comprise three experts per base model, trained from Qwen3-4B and Qwen3-8B. The first is trained on TeleLogs \citep{sana2025TeleLogs}, which requires identifying the root cause of 5G radio access network faults from radio measurements and cell configurations. The other two are trained on new tasks: CloudCore, which requires diagnosing faults in the 5G core and IMS from SIP signalling and configuration commands, and DataCom, which requires tracing paths and links across networks of switches and routers from device command outputs. To support reproducibility, and because these resources may be of independent interest to the community, we release both new datasets together with all six telecom experts. Finally, we consider the public Olmo 3 RL-Zero experts specializing in mathematics, coding, and instruction following. Within each setting, all experts are trained independently from the same base model. Appendix~\ref{app:setup} provides the checkpoint details, benchmarks, and evaluation protocols.

\paragraph{Evaluation framework.}
The primary objective of expert merging is to combine the specialized capabilities acquired by each expert. We evaluate how well these capabilities are preserved on each expert's domain benchmarks, which we refer to as \emph{skill retention}. However, the base model's capabilities and behavior extend well beyond these domains. Ideally, merging should integrate specialist capabilities while limiting unnecessary changes to this broader behavior. Since task-specific evaluations capture only part of these changes, we also examine how merging alters the base model's predictive distribution on general-domain inputs. We refer to this change as \emph{drift} and quantify it through the forward KL divergence from the base model:
\begin{equation}
    \text{Drift:}\qquad K(\Delta)=\mathbb{E}_{x\sim\mathcal{P}}\left[\mathrm{KL}\left(\pi_{\theta_0}(\cdot\mid x)\,\|\,\pi_{\theta_0+\Delta}(\cdot\mid x)\right)\right].
    \label{eq:kl_definition}
\end{equation}
where $\pi_\theta$ denotes the model's predictive distribution and $\mathcal{P}$ a distribution of general-domain prompts. Intuitively, drift measures how much less likely the base model's own answers become under the merged model. In practice, we measure drift using token-mean KL on base-generated responses to 805 AlpacaEval prompts \citep{dubois2024lc}. Further evaluation details are provided in Appendix~\ref{app:setup}.

\paragraph{Analytical framework.}
To interpret our empirical observations, we consider a local approximation of the effects of expert updates around the base model $\theta_0$. Let $J_i(\theta)$ denote the expected reward of model $\theta$ on domain $i$. For sufficiently small parameter updates, we use Taylor expansions of $J_i$ and $K$ to characterize how specialist reward and predictive drift respond to the composition of expert updates.

\subsection{Expert skills largely survive addition}

We first investigate whether capabilities acquired independently through RL can be combined by simply adding the corresponding parameter updates. As shown in Table~\ref{tab:skill_retention}, addition retains a substantial proportion of the gains acquired by individual experts across all four model settings. This is particularly striking on LLM-Fusion, where the merged model matches or exceeds the corresponding specialist on all eight benchmarks (Table~\ref{tab:benchmark}). Moreover, addition outperforms both multi-teacher on-policy distillation and joint RL training (65.5\% versus 63.3\% and 62.3\%, respectively) reported by \citet{wu2026fusion}, without requiring additional training.

Averaging, however, generally leads to poorer skill retention. On LLM-Fusion, averaging improves over the base model by only 1.4 points, compared to 8.8 points for addition. A similar pattern appears in both telecom settings, although Olmo shows a slight preference for averaging over full-strength addition. These results suggest that uniformly attenuating expert updates can unnecessarily dilute their acquired capabilities. Detailed benchmark-level results are provided in Appendix~\ref{app:skill_retention}.

\paragraph{Analytical interpretation.} Within our analytical framework, the gain in expected reward $J_i$ on domain $i$ under task arithmetic admits the following first-order approximation (see Appendix~\ref{app:analysis}):
\begin{equation}
    J_i\left(\theta_0+\lambda\sum_{j=1}^M\Delta_j\right)-J_i(\theta_0)
    \simeq
    \lambda\underbrace{g_i^\top\Delta_i}_{\text{Own-domain gain}}
    +\lambda\underbrace{\sum_{j\ne i}g_i^\top\Delta_j}_{\text{Cross-domain transfer}},
    \label{eq:addition}
\end{equation}
where $g_i=\nabla_\theta J_i(\theta_0)$. The reward gain thus comprises the contribution of the corresponding expert and the transfer induced by the other experts. Addition can preserve the acquired capabilities when negative cross-domain transfer is limited. Averaging, in contrast, attenuates the own-domain contribution by a factor of $M$, irrespective of the degree of interference between experts.

However, the limited interference observed on specialist benchmarks does not imply that combining expert updates has similarly limited effects on the base model's general behavior.

\begin{table}[t]
\centering
\small
\setlength{\tabcolsep}{5pt}
\begin{tabular}{lrrrrrrr}
\toprule
& Base & Experts & Average & \multicolumn{2}{c}{Addition} & \multicolumn{2}{c}{Scaled addition} \\
\cmidrule(lr){5-6}\cmidrule(lr){7-8}
Setting & Acc. & Acc. & Acc. & Acc. & KL & Acc. & KL \\
\midrule
LLM-Fusion & 56.7 & 63.6 & 58.1 & 65.5 & 0.0307 & \textbf{66.2} & 0.0233 \\
Telecom 4B & 26.4 & 76.7 & 58.2 & 67.1 & 0.1061 & \textbf{71.0} & 0.0562 \\
Telecom 8B & 34.4 & 84.1 & 66.6 & 71.7 & 0.3117 & \textbf{79.8} & 0.1334 \\
Olmo 3 & 23.7 & 52.0 & 43.8 & 42.8 & 0.1940 & \textbf{48.1} & 0.0620 \\
\bottomrule
\end{tabular}
\caption{\textbf{Skill retention and predictive drift under expert merging.} Accuracy is reported in percentage points on specialist benchmarks. Experts denotes the mean performance of individual experts on their respective domain benchmarks. Scaled addition uses the accuracy-best tested merging coefficient for each setting: $\lambda=0.9$ for LLM-Fusion, $0.75$ for both telecom settings, and $0.625$ for Olmo 3.}
\label{tab:skill_retention}
\end{table}

\subsection{Drift compounds under addition}
\label{sec:compound}

\begin{figure}[t]
    \centering
    \includegraphics[width=.5\linewidth]{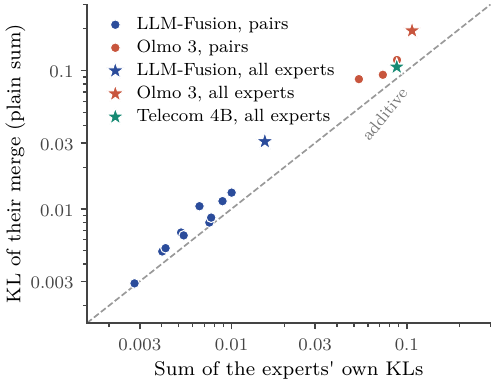}
    \caption{\textbf{Predictive drift compounds under expert addition.} Each point compares the sum of the individual experts' drifts with the measured drift of their combined update. Circles denote pairwise merges and stars denote full expert merges. The dashed diagonal corresponds to additive drift.}
    \label{fig:drift_compounds}
\end{figure}

We now investigate how the drift induced by individual experts accumulates when their updates are combined. Figure~\ref{fig:drift_compounds} compares the drift of combined updates, $K(\sum_i\Delta_i)$, with the sum of their individual drifts, $\sum_i K(\Delta_i)$. Remarkably, the former exceeds the latter in all 13 pairwise merges considered across LLM-Fusion and Olmo, as well as in all three full expert merges (LLM-Fusion, Olmo, and Telecom 4B). We call this phenomenon \emph{superadditive drift}. For full expert merges, the resulting drift is between 1.21 and 1.97 times the sum of the individual experts' drifts.

Interestingly, this phenomenon occurs even when the expert updates are nearly orthogonal in parameter space. On LLM-Fusion, cross terms between expert updates account for only 1.3\% of the squared norm of their sum, yet the resulting drift is nearly twice the sum of the individual drifts. Thus, limited alignment between expert updates in parameter space does not necessarily translate into limited interaction in predictive space. Additional measurements of expert update alignment and predictive drift are provided in Appendix~\ref{app:drift}.

\paragraph{Analytical interpretation.} To understand why nearly orthogonal expert updates can induce superadditive drift, we examine how drift locally depends on parameter updates. Within our analytical framework, since $K$ is nonnegative and vanishes at the base model, its first-order term is zero. Its leading-order approximation is therefore quadratic:
\begin{equation}
    K(\Delta)\simeq\frac{1}{2}\Delta^\top F\Delta,
    \label{eq:kl}
\end{equation}
where
\[
    F=\mathbb{E}_{x\sim\mathcal{P},\,y\sim\pi_{\theta_0}(\cdot\mid x)}
    \left[\nabla_\theta\log\pi_{\theta_0}(y\mid x)\nabla_\theta\log\pi_{\theta_0}(y\mid x)^\top\right]
\]
is the Fisher information matrix of the base model (see Appendix~\ref{app:analysis} for the derivation). Under addition, this gives
\begin{equation}
    K\left(\sum_i\Delta_i\right)\simeq
    \underbrace{\frac{1}{2}\sum_i\Delta_i^\top F\Delta_i}_{\text{Individual drifts}}
    +\underbrace{\sum_{i<j}\Delta_i^\top F\Delta_j}_{\text{Fisher cross terms}}.
    \label{eq:cross}
\end{equation}
While first-order reward gains are additive in the expert updates, predictive drift can be superadditive even within the local approximation. In particular, the excess drift depends on the Fisher-weighted inner products between expert updates rather than their Euclidean inner products. Thus, near-orthogonality in parameter space does not prevent from superadditive drift.

The quadratic approximation thus provides a mechanism for superadditive drift, although our pairwise experiments suggest that higher-order effects can further reinforce this phenomenon, particularly on LLM-Fusion (Appendix~\ref{app:pairwise}).

\subsection{Controlling drift through scaling}
\label{sec:scaling}

The different leading-order behavior of specialist reward and predictive drift motivates scaling the combined expert update. Within our analytical framework, letting $D=\sum_j\Delta_j$, we have
\begin{equation}
    J_i(\theta_0+\lambda D)-J_i(\theta_0)\simeq\lambda g_i^\top D,
    \qquad
    K(\lambda D)\simeq\frac{\lambda^2}{2}D^\top FD.
    \label{eq:scaling}
\end{equation}
This is the key asymmetry between the two properties: reward gains are first-order in the update, whereas drift is second-order. Reducing the merging coefficient $\lambda$ therefore reduces drift faster than it attenuates specialist reward gains.

Empirically, moderate scaling not only reduces drift but can also improve skill retention. Across all four model settings, intermediate merging coefficients achieve higher accuracy than both averaging and full-strength addition, while substantially reducing the drift induced by addition (Table~\ref{tab:skill_retention}). On Telecom 8B, for instance, reducing $\lambda$ from $1$ to $0.75$ improves accuracy from 71.7\% to 79.8\% while reducing drift by 57\%. Further attenuation, however, eventually dilutes specialist gains. Complete scaling sweeps are provided in Appendix~\ref{app:scaling}.

While scaling provides an effective means of controlling drift, it attenuates all parameter updates uniformly, regardless of their contribution to predictive drift or specialist capabilities. This raises the question of whether drift is distributed uniformly across the expert updates or concentrated in a subset of parameter coordinates that could be selectively reverted.

\section{From drift concentration to selective reversion}
\label{sec:where}

\subsection{Drift concentrates in sensitive coordinates}
Are the parameter updates that drive the merged model's gains the same ones that cause its drift? If they are not, it should be possible to merge experts without introducing substantial drift. Uniform scaling reduces the strength of expert updates equally across all parameter coordinates. We now investigate whether these coordinates contribute equally to drift.

\paragraph{Predictive sensitivity.}
The Fisher information matrix introduced in Section~\ref{sec:compound} describes how sensitive the base model's predictions are to small changes in its parameters. Since the full Fisher is intractable for models of this size, we consider its diagonal. We define the sensitivity of parameter coordinate $c$ as
\begin{equation}
    f_c=\mathbb{E}_{x\sim\mathcal{P},\,y\sim\pi_{\theta_0}(\cdot\mid x)}
    \left[\left(\frac{\partial\log\pi_{\theta_0}(y\mid x)}{\partial\theta_c}\right)^2\right]=F_{cc}.
    \label{eq:sensitivity}
\end{equation}
Denoting by $\delta_c$ the change in coordinate $c$ associated with a parameter update $\Delta$, the diagonal approximation of drift is
\begin{equation}
    \widetilde K(\Delta)=\frac{1}{2}\sum_c f_c\delta_c^2.
    \label{eq:diagonal_drift}
\end{equation}
Under this approximation, a coordinate's contribution to drift depends on both the magnitude of its update and the base model's sensitivity to changes along that coordinate. Even a small update can therefore strongly affect predictions if it falls on a highly sensitive coordinate.

\paragraph{Drift concentration.}
We first examine the drift distribution under the diagonal approximation. Let $D=\sum_j\Delta_j$ be the combined expert update, with $\delta_c$ denoting its $c$-th coordinate. We define the squared-update mass of a set of coordinates $S$ as $\sum_{c\in S}\delta_c^2$. Ranking coordinates by decreasing sensitivity $f_c$, we find that, across our four model settings, the most sensitive coordinates, accounting for just 0.25\% of the total squared-update mass, contribute between 57\% and 80\% of the estimated drift. This suggests that a large fraction of drift could be removed by reverting only a small fraction of the learned update.

\begin{figure}[t]
    \centering
    \includegraphics[width=.6\linewidth]{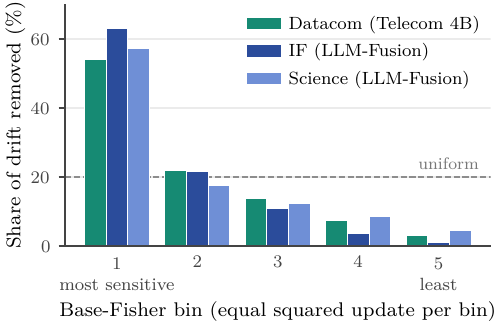}
    \caption{\textbf{Drift reduction concentrates in sensitive coordinates.} Each expert update is partitioned into five groups of equal squared-update mass, ordered by decreasing sensitivity. Each group is independently reverted to its base-model values. Bars represent the share of the sum of measured drift reductions attributable to each group. The dashed line indicates a uniform distribution of reductions.}
    \label{fig:drift_concentrates}
\end{figure}

To investigate whether this concentration holds beyond the diagonal approximation, we conduct reversion experiments on individual experts. We rank the coordinates of each expert update by decreasing sensitivity $f_c$ and partition them into five groups of equal squared-update mass. We then revert each group separately to its base-model values and measure the resulting reduction in drift. Figure~\ref{fig:drift_concentrates} shows that reverting the most sensitive group consistently produces the largest reduction, accounting for 54--63\% of the sum of the measured reductions across the five groups.

Both analyses suggest that drift can be reduced more effectively by targeting sensitive coordinates than by treating all parameter coordinates equally. Further experimental details and concentration measurements are provided in Appendix~\ref{app:concentration}.

\subsection{Sensitive coordinates are shared across domains}

Having established that drift is concentrated in sensitive coordinates, we now investigate whether these coordinates are specific to individual domains or largely shared across them.

To this end, we estimate sensitivity separately on each domain's prompt distribution and jointly using the pooled distributions. We identify the most sensitive coordinates in each case, obtaining domain-specific sets and a shared set. On Telecom 4B, the shared set captures 81--91\% of each domain-specific set, approximately 30 times the overlap expected by chance. Similarly high overlaps are observed on Telecom 8B, ranging from 69\% to 100\%. These results suggest that the coordinates the base model is most sensitive to are largely shared across domains.

Importantly, reverting a common set of sensitive coordinates also substantially reduces the drift induced by individual experts. Across the experts considered, reverting coordinates accounting for approximately 3\% of the squared-update mass of the combined $D$ reduces individual expert drift by 38--78\%. Together, these observations suggest that drift can be controlled across experts by targeting a common set of sensitive coordinates, rather than identifying a separate set for each expert. Detailed overlap and reversion experiments are provided in Appendix~\ref{app:shared_sensitivity}.

\subsection{Fisher-guided selective reversion}
\label{sec:reversion}

Our findings suggest that drift can be controlled by reverting a common set of sensitive coordinates while retaining the remaining expert updates at full strength. However, sensitive coordinates may also contribute to specialist capabilities. We therefore seek to reduce drift while limiting how much we modify the combined expert update.

\paragraph{Constrained drift minimization.}
Recall that $D=\sum_j\Delta_j$ denotes the combined expert update. Let $r$ denote the update removed through reversion. We formulate our objective as
\begin{equation}
    \min_r K(D-r)
    \quad\text{subject to}\quad
    \|r\|_2^2\leq\varepsilon\|D\|_2^2,
    \qquad r_c\in\{0,\delta_c\},
    \label{eq:constrained_drift}
\end{equation}
where $\delta_c$ denotes the $c$-th coordinate of $D$ and $\varepsilon$ controls the fraction of squared-update mass that can be removed. The constraint limits the departure from the full-strength sum, while the binary choice ensures that each coordinate either retains its update at full strength or returns to its base-model value.

Under the diagonal approximation, reverting a coordinate $c$ removes an estimated drift of $\frac{1}{2}f_c\delta_c^2$ at a squared-update cost of $\delta_c^2$. For nonzero updates, the estimated drift reduction per unit of squared-update mass removed is therefore
\begin{equation}
    \frac{\frac{1}{2}f_c\delta_c^2}{\delta_c^2}
    =\frac{1}{2}f_c.
    \label{eq:reversion_efficiency}
\end{equation}
Ranking coordinates by decreasing sensitivity $f_c$ is thus optimal in the fractional relaxation of the selection problem (Appendix~\ref{app:reversion}). This motivates selecting the most sensitive coordinates within the prescribed budget.

\paragraph{Comparison with uniform scaling.}
Under our analytical framework, we now examine when selective reversion reduces drift more effectively than uniform scaling. Let $S_\varepsilon$ denote the selected set of sensitive coordinates. Under the diagonal approximation, the fraction of drift removed through selective reversion is
\begin{equation}
    R(\varepsilon)=
    \frac{\sum_{c\in S_\varepsilon}f_c\delta_c^2}
    {\sum_c f_c\delta_c^2}.
    \label{eq:concentration_ratio}
\end{equation}
For a fair comparison, we consider uniform scaling that induces the same squared parameter displacement from the full-strength sum. For a reversion budget of $\varepsilon$ that is fully utilized, this corresponds to $\lambda=1-\sqrt{\varepsilon}$ and removes a fraction $1-\lambda^2=2\sqrt{\varepsilon}-\varepsilon$ of the estimated drift. 
This leads to the following result.

\begin{proposition}[Selective reversion versus uniform scaling]
Under the diagonal approximation, selective reversion removes more drift than uniform scaling at equal squared parameter displacement $\varepsilon\|D\|_2^2$ if and only if
\begin{equation}
    R(\varepsilon)>2\sqrt{\varepsilon}-\varepsilon.
    \label{eq:concentration_criterion}
\end{equation}
\end{proposition}
The advantage of selective reversion thus depends on how concentrated drift is in sensitive coordinates. Our observations in the preceding subsections suggest that this condition can be satisfied even for small reversion budgets.

\paragraph{Proposed method.}
Based on these observations, we propose Fisher-guided selective reversion (Algorithm~\ref{alg:mask}). We estimate coordinate sensitivities from responses generated by the base model on prompts from each domain, rather than on the general prompts used to measure drift, so that coordinate selection remains separate from evaluation. To avoid giving longer responses disproportionate weight, we compute squared gradients of the token-mean log-likelihood, average them within each domain, and pool the resulting sensitivity estimates across domains. We then construct a binary mask $m$ by setting $m_c=0$ for the most sensitive coordinates selected within the prescribed squared-update-mass budget and $m_c=1$ elsewhere. The merged model is given by
\begin{equation}
    \theta_{\mathrm{merge}}=\theta_0+m\odot D,
    \label{eq:fisher_merge}
\end{equation}
where $\odot$ denotes element-wise multiplication. This reverts the selected coordinates to their base-model values while retaining all remaining updates at full strength. The method requires no additional training. Details of the sensitivity estimator are provided in Appendix~\ref{app:reversion}.

\begin{algorithm}[t]
\caption{Fisher-guided selective reversion}
\label{alg:mask}
\begin{algorithmic}[1]
\Require Base model $\theta_0$, experts $\{\theta_j\}_{j=1}^M$, domain prompts $\{\mathcal D_j\}_{j=1}^M$, budget $\varepsilon$, samples per domain $N$
\State $D\gets\sum_{j=1}^M(\theta_j-\theta_0)$
\State Sample $N$ base-model responses per domain
\State Estimate pooled coordinate sensitivities $\widehat f_c$
\State Rank coordinates by decreasing $\widehat f_c$
\State Select the longest ranked prefix $S$ satisfying $\sum_{c\in S}\delta_c^2\leq\varepsilon\|D\|_2^2$
\State $m_c\gets\mathbbm{1}[c\notin S]$ for every coordinate $c$
\State \Return $\theta_{\mathrm{merge}}=\theta_0+m\odot D$
\end{algorithmic}
\end{algorithm}

\section{Experiments}
\label{sec:experiments}

\paragraph{Experimental protocol.}
We develop our reversion strategy on the two telecom settings, whose datasets and experts we release, resulting in budgets of 3.19\% and 3.68\% of the squared-update mass for the 4B and 8B models, respectively.\footnote{During development on telecom, we varied the fraction of pooled Fisher mass covered by the reversion mask. The selected thresholds of 80\% and 85\% for 4B and 8B, respectively, correspond to 3.19\% and 3.68\% of thTele squared-update mass. Motivated by these observations, we adopt a simpler fixed budget of 3\% for the remaining settings.} We then transfer a fixed budget of 3\% to LLM-Fusion and Olmo 3 without further tuning. Since all four settings are publicly available, both the development and transfer results can be independently reproduced. We estimate coordinate sensitivities separately for each model, but the reversion procedure remains unchanged. Details of the budget selection are provided in Appendix~\ref{app:reversion}.

\subsection{Selective reversion reduces drift more effectively than uniform scaling}
\label{sec:drift_reduction}

We first investigate whether the advantage of selective reversion predicted by our analytical framework holds empirically. To this end, we compare selective reversion with uniform scaling at equal squared parameter displacement from the full-strength sum, using the scaling coefficient $\lambda=1-\sqrt{\varepsilon}$ corresponding to each realized reversion budget.

Table~\ref{tab:concentration} reports both the predicted and measured drift reductions relative to the full-strength sum. Under the diagonal approximation, selective reversion is expected to remove between 70\% and 88\% of the drift, compared with only 32--35\% for uniform scaling. Although the approximation overestimates the drift reduction achieved by selective reversion, the predicted advantage holds across all four model settings. At equal displacement, selective reversion reduces measured drift by 60--80\%, compared with 35--46\% for uniform scaling.

\begin{table}[t]
\centering
\small
\setlength{\tabcolsep}{5pt}
\begin{tabular}{lccccc}
\toprule
& & \multicolumn{2}{c}{Predicted reduction} & \multicolumn{2}{c}{Measured reduction} \\
\cmidrule(lr){3-4}
\cmidrule(lr){5-6}
Setting & $\varepsilon$ (\%) & Scaling & Reversion & Scaling & Reversion \\
\midrule
LLM-Fusion & 2.99 & 31.6 & 77.6 & 39.4 & \textbf{59.6} \\
Telecom 4B & 3.19 & 32.6 & 80.4 & 34.9 & \textbf{63.4} \\
Telecom 8B & 3.68 & 34.7 & 87.6 & 46.4 & \textbf{80.0} \\
Olmo 3 & 3.00 & 31.6 & 69.8 & 38.6 & \textbf{61.1} \\
\bottomrule
\end{tabular}
\caption{\textbf{Selective reversion removes more drift than uniform scaling at equal squared parameter displacement.} All reductions are expressed as percentages relative to the full-strength sum. Predicted reductions are computed under the diagonal approximation, while measured reductions are obtained from KL evaluations.}
\label{tab:concentration}
\end{table}

These results confirm that the concentration of drift identified in Section~\ref{sec:where} can be exploited to control drift more effectively than by uniformly attenuating expert updates. The remaining question is whether this advantage comes at the expense of specialist capabilities.

\subsection{Selective reversion improves the accuracy--drift trade-off}
\label{sec:tradeoff}

Having established that selective reversion reduces drift more effectively than uniform scaling, we now investigate whether it also leads to better retention of specialist capabilities.

\paragraph{Baselines.}
We primarily compare against scaled task arithmetic \citep{ilharco2023task}, whose effectiveness as a merging strategy has been highlighted in recent systematic evaluations \citep{hitit2026systematic,he2025mergebench,tang2025fusionbench}. As shown in Section~\ref{sec:scaling}, appropriate scaling substantially improves upon both averaging and full addition. To provide a strong reference, we retrospectively select the scaling coefficient that maximizes accuracy on each evaluation suite over the tested coefficients. In contrast, the reversion budget is fixed before evaluation on LLM-Fusion and Olmo 3. We additionally compare against TIES \citep{yadav2023ties} and DARE \citep{yu2024dare}, which mitigate interference through alternative mechanisms.

\begin{figure}[t]
\centering
\includegraphics[width=0.8\linewidth]{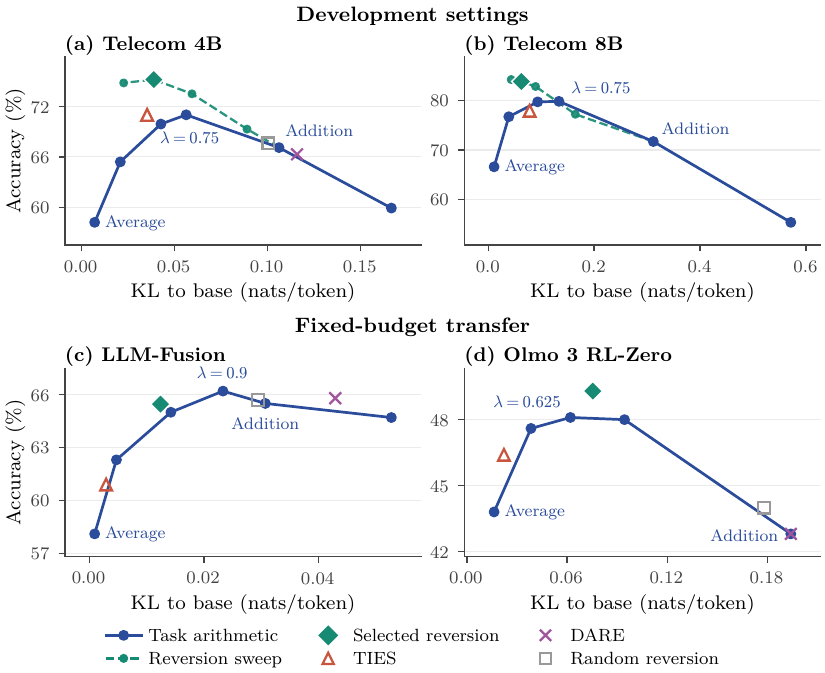}
\caption{\textbf{Selective reversion improves the accuracy--drift trade-off.} Solid lines connect task-arithmetic merges at different scaling coefficients. Dashed lines connect selective reversion configurations explored during development on telecom. Diamonds indicate the selected reversion configurations, corresponding to a fixed 3\% squared-update-mass budget on LLM-Fusion and Olmo 3. Other merging baselines are shown as individual markers.}
\label{fig:accuracy_drift}
\end{figure}

\paragraph{Accuracy--drift trade-off.}
Figure~\ref{fig:accuracy_drift} presents the accuracy--drift trade-off obtained by varying the scaling coefficient of task arithmetic and, on telecom, the selective reversion budget. Across both telecom model sizes, selective reversion achieves substantially higher accuracy than uniform scaling. At the selected reversion budgets, accuracy increases from 71.0\% to 75.2\% on Telecom 4B and from 79.8\% to 83.8\% on Telecom 8B, while reducing drift by 31\% and 53\%, respectively, relative to the accuracy-best tested scalar. Larger reversion budgets further reduce drift but yield diminishing returns in accuracy.

\paragraph{Fixed-budget transfer.}
The advantage of selective reversion extends beyond the settings used to develop the method. On LLM-Fusion, the fixed 3\% budget preserves the aggregate accuracy of full addition (65.5\%) while removing approximately 60\% of its drift. Compared with the accuracy-best tested scalar ($\lambda=0.9$), selective reversion reduces drift by 47\% with a relatively small accuracy difference ($-0.78$ percentage points, 95\% CI $[-1.73,0.16]$).

On Olmo 3, selective reversion achieves an aggregate accuracy of 49.3\%, exceeding the best tested accuracy scalar by 1.3 percentage points (95\% CI $[0.3,2.3]$), though with slightly higher drift. Compared with scaling at $\lambda=0.75$, selective reversion improves accuracy while reducing drift by 20\%. These results demonstrate that a common reversion budget can achieve favorable accuracy--drift trade-offs across different expert domains, base checkpoints, and model families, without further budget tuning.

\begin{table}[t]
\centering
\small
\setlength{\tabcolsep}{3.5pt}
\begin{tabular}{@{}lrrrrrrrr@{}}
\toprule
& \multicolumn{4}{c}{Development settings} & \multicolumn{4}{c}{Fixed-budget transfer} \\
\cmidrule(lr){2-5}
\cmidrule(lr){6-9}
& \multicolumn{2}{c}{Telecom 4B} & \multicolumn{2}{c}{Telecom 8B} & \multicolumn{2}{c}{LLM-Fusion} & \multicolumn{2}{c}{Olmo 3} \\
\cmidrule(lr){2-3}
\cmidrule(lr){4-5}
\cmidrule(lr){6-7}
\cmidrule(lr){8-9}
Method & Acc. & KL & Acc. & KL & Acc. & KL & Acc. & KL \\
\midrule
Addition & 67.1 & .1061 & 71.7 & .3117 & 65.5 & .0307 & 42.8 & .1940 \\
Scaled TA & 71.0 & .0562 & 79.8 & .1334 & \textbf{66.2} & .0233 & 48.1 & .0620 \\
TIES & 71.0 & \textbf{.0352} & 77.9 & .0781 & 60.9 & \textbf{.0029} & 46.4 & \textbf{.0222} \\
DARE & 66.3 & .1158 & -- & -- & 65.8 & .0429 & 42.8 & .1940 \\
\midrule
Reversion (ours) & \textbf{75.2} & .0388 & \textbf{83.8} & \textbf{.0624} & 65.5 & .0124 & \textbf{49.3} & .0754 \\
\bottomrule
\end{tabular}
\caption{\textbf{Comparison of merging methods.} Scaled TA uses the accuracy-best tested coefficient on each evaluation suite, while selective reversion uses a fixed 3\% budget on the transfer settings. Higher accuracy and lower KL are better.}
\label{tab:main}
\end{table}

\paragraph{Comparison with other merging methods.}
Table~\ref{tab:main} compares selective reversion with alternative merging strategies. TIES often achieves low drift, but at the expense of specialist accuracy, particularly on LLM-Fusion and Olmo 3. DARE does not consistently improve upon full addition. Selective reversion instead achieves a favorable balance between specialist accuracy and drift across the four settings. Detailed per-benchmark results are provided in Appendix~\ref{app:skill_retention}.

\paragraph{The choice of reverted coordinates matters.}
To investigate whether these improvements arise from sensitivity-based selection rather than simply removing a small portion of the combined update, we compare against random and magnitude-based reversion at comparable squared-update-mass budgets. On Telecom 4B, random and largest-magnitude reversion achieve accuracies of 67.6\% and 67.8\%, respectively, compared with 75.2\% for sensitivity-based reversion, while retaining substantially more drift. Random reversion similarly removes little drift on LLM-Fusion. These results highlight the importance of identifying sensitive coordinates rather than indiscriminately removing expert updates. Further comparisons with alternative coordinate rankings are provided in Appendix~\ref{app:controls}.

Taken together, these results suggest that selectively controlling drift can preserve, and in some settings improve, the specialist capabilities acquired through expert addition. We next investigate whether this also translates into better preservation of the base model's general behavior.

\subsection{Selective reversion helps preserve general behavior}
\label{sec:behavior}

So far, we have shown that selective reversion can substantially reduce drift while retaining specialist capabilities. We now investigate whether these reductions are accompanied by better preservation of the base model's general behavior.

\begin{figure}[t]
\centering
\includegraphics[width=.55\linewidth]{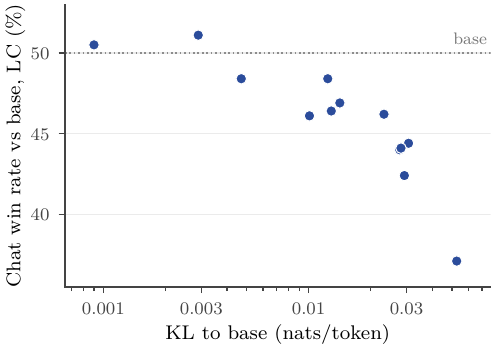}
\caption{\textbf{Drift is negatively associated with general chat quality.} Each point represents one of 13 LLM-Fusion merges evaluated using length-controlled AlpacaEval against the base model (seed 0).}
\label{fig:kl_chat}
\end{figure}

\paragraph{Drift and general chat quality.}
We first examine the relationship between drift and general chat quality using the length-controlled AlpacaEval win rate \citep{dubois2024lc}, with the base model as the reference. Across 13 LLM-Fusion merges, we observe a strong negative correlation between drift and chat quality (Spearman $\rho=-0.885$, 95\% CI $[-0.956,-0.665]$; Figure~\ref{fig:kl_chat}). This observation provides empirical support for using drift as an indicator of behavioral preservation.

Consistent with this relationship, selective reversion improves the raw chat win rate over full addition by 3.04 percentage points (95\% CI $[1.21,4.85]$). Compared with the accuracy-best tested scalar, it also improves the length-controlled win rate from 42.5\% to 44.9\%, with a paired difference of 2.39 percentage points (95\% CI $[0.33,4.46]$) across three generation seeds. Similar improvements over scaled task arithmetic are observed on both telecom model sizes, suggesting that the benefits of selective reversion extend beyond specialist accuracy.

\paragraph{Changes in generation behavior.}
Expert addition can also substantially alter the way models generate responses. On LLM-Fusion, full addition increases the mean response length across specialist benchmarks from 3,256 to 4,184 tokens, while selective reversion partially reverses this increase to 3,768 tokens. Interestingly, we observe the opposite effect on Olmo 3, where full addition reduces response length to 46\% of that of the base model. On code benchmarks, for instance, the mean response length decreases from 5,439 tokens for the code expert to 340 tokens after addition, and recovers to 1,768 tokens with selective reversion. Such changes can also affect out-of-domain performance under constrained generation budgets (Appendix~\ref{app:behavior}). These observations suggest that expert addition can substantially alter generation behavior in either direction, and that selective reversion can partially mitigate these effects.

\paragraph{Drift as a proxy for behavioral preservation.}
Although drift is strongly associated with chat quality across the evaluated merges, lower drift does not necessarily imply better behavior. For instance, the LLM-Fusion model obtained through MOPD \citep{wu2026fusion} exhibits lower drift than our selectively reverted model (0.0046 versus 0.0124), but also lower length-controlled chat quality in the same single-seed evaluation (43.0\% versus 48.4\%). Drift should therefore be considered alongside direct behavioral and capability evaluations, rather than as an objective to minimize in isolation.\\

\noindent Additional behavioral evaluations and statistical comparisons are provided in Appendix~\ref{app:behavior}.

\section{Related work}

\paragraph{Model merging and task interference.}
Task arithmetic combines the parameter updates of models independently fine-tuned from a common base \citep{ilharco2023task}. Ortiz-Jimenez et al.~\citep{ortizjimenez2023tangent} connect its effectiveness to functional weight disentanglement and improve it through tangent-space linearization. Other approaches seek to mitigate interference between task updates, for instance by resolving sign disagreements \citep{yadav2023ties} or identifying task-specific parameter supports \citep{he2024localize,wang2024tall,yan2025calm}. Despite these advances, recent systematic studies identify task arithmetic as a competitive approach to merging language models and highlight the importance of selecting appropriate merging coefficients \citep{hitit2026systematic,he2025mergebench,tang2025fusionbench,chen2025fw}. Our work examines a complementary question: whether compatibility between specialized capabilities also implies preservation of the base model's general behavior.

\paragraph{Merging RL-trained experts.}
Recent work has investigated whether capabilities acquired through reinforcement learning can be combined through weight merging. Wang et al.~\citep{wang2026mix} report limited cross-domain interference and substantial retention of specialist capabilities. In contrast, RAM \citep{yuan2026ram} identifies the dilution of sparse, task-specific updates under global attenuation, while ResMerge \citep{sun2026resmerge} highlights the importance of residual spectral components in retaining RL-acquired capabilities. These studies primarily investigate how specialized capabilities are encoded and retained during merging. We complement them by distinguishing skill retention from drift, showing that successful capability integration can coexist with substantial changes in general model behavior. This distinction motivates investigating whether these changes can be reduced without uniformly attenuating expert updates.

\paragraph{Sparse and sensitivity-based merging.}
Several approaches exploit the non-uniform distribution of task information across parameters. Model Breadcrumbs removes large-magnitude outliers and near-zero entries from individual task vectors \citep{davari2024breadcrumbs}, while task-specific masking methods identify parameter subsets associated with individual capabilities or agreement between experts \citep{he2024localize,wang2024tall,yan2025calm}. Recent work also finds that RL fine-tuning modifies relatively sparse subnetworks \citep{mukherjee2025sparse}. Beyond weight-space criteria, FISH Mask uses Fisher information to identify trainable coordinates for sparse adaptation \citep{sung2021fish}, and Fisher-weighted merging uses parameter importance to consolidate independently trained models \citep{matena2022fisher}. A recent second-order analysis further connects multi-teacher on-policy distillation to Fisher-weighted merging \citep{liu2026fisher}. Our objective differs from these approaches: rather than identifying parameters to adapt or determining which expert updates to retain, we identify trained changes that disproportionately affect the base model's predictions. This motivates reverting a common set of sensitive coordinates while preserving the remaining updates at full strength.

\paragraph{Forgetting and behavioral preservation.}
Preserving previously acquired capabilities when learning new ones is a central concern in continual learning and model adaptation \citep{kirkpatrick2017overcoming}. Recent work on RL fine-tuning connects changes in the model's predictive distribution to the retention of previously acquired capabilities \citep{shenfeld2025razor}. Whereas this literature primarily examines behavioral preservation during training, we study it during the composition of independently trained models. In particular, we investigate how drift accumulates when expert updates are combined, whether it can be inferred from their weight-space relationships, and whether it can be selectively reduced at merge time.

\section{Discussion}

Our findings highlight a distinction between the compatibility of specialist capabilities and the compatibility of their effects on general model behavior. Expert updates can exhibit limited interference on specialist tasks while inducing reinforcing changes in the base model's predictions. Weight-space alignment alone is therefore insufficient to characterize interference during merging.

Selective reversion illustrates how accounting for the base model's sensitivity can improve capability integration. More broadly, our results suggest that merging strategies should consider not only which expert updates to combine, but also how the base model responds to these updates.

Our study has several limitations. The analytical framework relies on local and diagonal approximations, and the generality of the reversion budget remains to be established across a broader range of models and expert collections. Moreover, preserving general chat quality does not necessarily imply retaining all pre-existing capabilities. A more systematic investigation of out-of-domain capability preservation is an important direction for future work.

\bibliographystyle{plainnat}
\bibliography{references}

\clearpage
\appendix
\section{Experimental setup and evaluation}
\label{app:setup}

\subsection{Models and expert collections}
Each expert collection comprises independently RL-trained specialists initialized from the same base checkpoint within that collection. Table~\ref{tab:appendix_setup} summarizes the settings. The two Qwen3-4B collections are distinct: LLM-Fusion uses Qwen3-4B-Instruct-2507, whereas Telecom 4B uses Qwen3-4B. The telecom experts are trained on TeleLogs \citep{sana2025TeleLogs}, CloudCore, and DataCom. We release the CloudCore and DataCom datasets together with all six telecom experts. LLM-Fusion and Olmo use the corresponding public expert collections. The expert training procedure is GRPO, in all four settings.

\begin{table}[!htbp]
\centering\small
\setlength{\tabcolsep}{4pt}
\begin{tabular}{@{}lll@{}}
\toprule
Setting & Base checkpoint & Expert domains \\
\midrule
LLM-Fusion & Qwen3-4B-Instruct-2507 & Math, science, code, IF, agent \\
Telecom 4B & Qwen3-4B & CloudCore, DataCom, TeleLogs \\
Telecom 8B & Qwen3-8B & CloudCore, DataCom, TeleLogs \\
Olmo 3 RL-Zero & Olmo-3-1025-7B & Math, code, IF \\
\bottomrule
\end{tabular}
\caption{Model settings and specialist domains. IF denotes instruction following.}
\label{tab:appendix_setup}
\end{table}

\subsection{Specialist evaluation}
On LLM-Fusion, we compute mean@16 per problem and then average the eight benchmark means with equal weights (mean8). The benchmarks differ in size, from 30 problems on AIME25 to 541 on IFEval. LLM-Fusion uses non-thinking generation at temperature 0.6, top-$p=0.95$, and a 16k-token limit. On Olmo 3, we average the benchmark scores within each domain and give the three domains equal weight. Scores across collections are not directly comparable.

\paragraph{Telecom evaluation protocol.} 
The primary telecom score (avg3) averages the three domain scores with equal weights. TeleLogs \citep{sana2025TeleLogs} is scored by exact match of the predicted root-cause label among eight candidates (864 test problems). CloudCore (500 test problems) requires a structured diagnosis with four fields, and its score is a weighted sum: fault type (0.15) and faulty network element (0.20) are scored by exact match, while root cause (0.50) and solution (0.15) are scored by the fraction of key configuration tokens from the reference (command names, parameter assignments, and number prefixes) that appear in the response. DataCom (500 test problems) comprises three subtasks with structured answers, each scored with partial credit: Layer-2 path reconstruction by position-wise hop match, Layer-3 next-hop identification by $0.7$ times the overlap of next-hop options plus $0.3$ times the fraction of matched address and interface fields, and topology extraction by the overlap of undirected port-pair sets, where the overlap of sets $A$ and $B$ is $|A \cap B| / \max(|A|, |B|)$. The scoring code is released with the datasets. Telecom evaluations use temperature 0.6 and a 5,000-token output limit.

\paragraph{Olmo evaluation protocol.}
The base is \texttt{allenai/Olmo-3-1025-7B}; the three experts are the corresponding public Math, Code, and IF releases. The base has no canonical chat template: math uses its plain-text problem template, while code and instruction following use ChatML-style prompts. We retain these templates both for evaluation and for base-answer sampling. Evaluation allows up to 16,384 generated tokens. AIME and AMC use mean@16 with temperature 1 and top-$p=0.95$; code uses ten samples per problem for pass@1 with temperature 1 and top-$p=1$; IFEval uses prompt-strict scoring with four generations per prompt at temperature 0.6 and top-$p=0.95$; IFBench uses strict scoring. We also evaluate the publicly released joint-domain Mix checkpoint.

\subsection{CloudCore and DataCom datasets}
\label{app:telecom_data}

Table~\ref{tab:telecom_data} summarizes the two telecommunications datasets released with this work. Both consist of diagnosis problems whose inputs are long device or network logs and whose answers are structured, which enables the partial-credit scoring described in Appendix~\ref{app:setup}.

\begin{table}[h]
\centering
\small
\begin{tabular}{p{0.2\linewidth}p{0.35\linewidth}p{0.35\linewidth}}
\toprule
 & CloudCore & DataCom \\
\midrule
Network area & 5G core and IMS & Data communication (switches and routers) \\
Input & SIP signalling flows and configuration commands & Device command outputs (interfaces, routing, MAC, ARP, and neighbor tables) \\
Task & Identify fault type, faulty network element, root cause, and fix & Reconstruct Layer-2 paths, identify Layer-3 next hops, or extract port-level topology \\
Answer format & JSON with four fields & Ordered hop list, next-hop record, or set of port pairs \\
Train / test & 2{,}100 / 500 & 2{,}384 / 500 \\
Mean input length & 3{,}869 tokens & 4{,}358 tokens \\
Scoring & Weighted four-field partial credit & Subtask-specific partial credit \\
\bottomrule
\end{tabular}
\caption{Summary of the released telecommunications datasets. Input lengths use the Qwen2.5 tokenizer.}
\label{tab:telecom_data}
\end{table}

\subsection{Drift measurement}
We measure forward KL on responses generated by the base model for 805 AlpacaEval prompts. Given a fixed set of base-generated responses $y_a$ of lengths $T_a$, the reported token-mean quantity is
\begin{equation}
\widehat K(\Delta)=\frac{\sum_a\sum_{t=1}^{T_a}\mathrm{KL}\!\left(\pi_{\theta_0}(\cdot\mid x_a,y_{a,<t})\,\|\,\pi_{\theta_0+\Delta}(\cdot\mid x_a,y_{a,<t})\right)}{\sum_a T_a}.
\label{eq:measured_drift}
\end{equation}
Both models are evaluated on the same prefixes using teacher forcing. This is measured in nats/token; it is a finite-sample, length-normalized counterpart to the sequence-level KL in the analytical framework, not the unnormalized sequence KL itself. Alternative per-state averaging conventions give different magnitudes and are not mixed with these measurements. Telecom and LLM-Fusion use bf16 autocast; Olmo uses fp32 inference despite the original checkpoints being released in bf16. On Olmo, the reference responses are capped at 4,000 tokens, and 189 of 805 (23.5\%) reach this cap. The separate base-answer samples used to estimate sensitivity are described in Appendix~\ref{app:reversion}.

\subsection{Uncertainty and reference models}
Benchmark comparisons use paired bootstraps with 10,000 resamples when indicated. On LLM-Fusion, resampling is stratified by benchmark to match the suite-equal mean8; on Olmo, we use equal domain weights and equal benchmark weights within each domain. These intervals characterize evaluated-task uncertainty, not variation across independently trained experts. Telecom repeated evaluations are reported separately in Appendix~\ref{app:skill_retention}. Chat comparisons use prompt-clustered bootstrap resampling (Appendix~\ref{app:behavior}). Published LLM-Fusion Mix RL and MOPD specialist scores are taken from \citet{wu2026fusion}; their drift and chat scores are from our evaluation. These trained consolidation references are not weight merges. The Olmo Mix scores are our evaluations of the public joint-training checkpoint.

\clearpage
\section{Detailed specialist results}
\label{app:skill_retention}
\label{app:bench}
\label{app:merge_results}

\subsection{LLM-Fusion}

\begin{table}[!htbp]
\centering\scriptsize
\setlength{\tabcolsep}{3.5pt}
\begin{tabular}{@{}lrrrrrrrrr@{}}
\toprule
Model & A25 & A26 & GPQA & LCB5 & LCB6 & BFCL & IFEval & IFBench & avg8\\
\midrule
Base & 48.5 & 52.3 & 58.1 & 58.9 & 59.5 & 63.5 & 84.1 & 28.2 & 56.7\\
Math & 51.0 & 58.8 & 61.0 & 60.0 & 60.7 & 63.0 & 84.2 & 31.1 & 58.7\\
Science & 50.2 & 56.0 & 61.8 & 59.4 & 60.3 & 64.6 & 84.0 & 30.7 & 58.4\\
Code & 50.0 & 55.2 & 58.3 & 63.2 & 64.5 & 64.9 & 83.8 & 30.5 & 58.8\\
IF & 46.7 & 53.3 & 59.3 & 58.4 & 59.1 & 52.5 & 89.5 & 48.1 & 58.4\\
Agent & 49.6 & 54.4 & 58.8 & 59.3 & 60.1 & 71.7 & 83.6 & 30.1 & 58.4\\
Plain sum & 53.8 & 61.5 & 65.4 & 67.5 & 64.7 & 72.2 & 89.6 & 49.4 & 65.5\\
Scaled 0.75 & 55.8 & 62.5 & 63.4 & 65.9 & 65.1 & 72.0 & 89.3 & 45.8 & 65.0\\
Mix RL$^\dagger$ & 53.0 & 59.0 & 61.1 & 63.9 & 64.1 & 71.3 & 85.9 & 39.8 & 62.3\\
MOPD$^\dagger$ & 51.2 & 57.5 & 62.3 & 63.5 & 63.1 & 72.4 & 89.2 & 47.3 & 63.3\\
TIES & 52.5 & 58.5 & 62.1 & 62.2 & 62.3 & 68.2 & 86.9 & 34.6 & 60.9\\
\bottomrule
\end{tabular}
\caption{LLM-Fusion mean@16 accuracy (\%). $^\dagger$Published Mix RL and MOPD results from \citet{wu2026fusion}.}
\label{tab:benchmark}
\end{table}

The sum of the five individual experts' gains on AIME25 is 5.0 points, compared with a gain of 5.3 for full addition; on GPQA the corresponding gains are 8.7 and 7.3 points (computed from the displayed rounded scores). These comparisons illustrate how the first-order picture tracks observed benchmark gains. Selective reversion retains aggregate accuracy but can affect individual skills: IFBench decreases from 49.40 to 46.06 (Table~\ref{tab:controls}).

The unrounded mean8 scores are 65.5024 for full addition, 65.4566 for selective reversion, and 64.9653 for task arithmetic at $\lambda=0.75$. The accuracy-best tested scalar ($\lambda=0.9$) scores 66.2. Table~\ref{tab:paired} reports paired differences.

\begin{table}[!htbp]
\centering\small
\begin{tabular}{@{}lr@{}}
\toprule
Suite-equal paired accuracy contrast (points) & Difference [95\% interval]\\
\midrule
Fisher mask $-$ plain sum & $-0.04$ [$-0.89,+0.82$]\\
Fisher mask $-$ scaled sum $0.75$ & $+0.48$ [$-0.25,+1.24$]\\
Fisher mask $-$ scaled sum $0.9$ & $-0.78$ [$-1.73,+0.16$]\\
Scaled sum $0.75$ $-$ plain sum & $-0.53$ [$-1.29,+0.22$]\\
Scaled sum $0.5$ $-$ plain sum & $-3.22$ [$-4.39,-2.08$]\\
\bottomrule
\end{tabular}
\caption{Paired LLM-Fusion mean8 accuracy differences, with benchmark-stratified bootstrap intervals.}
\label{tab:paired}
\end{table}

\subsection{Telecom}

The selected reversion configurations were evaluated three times: Telecom 4B scores $75.17\pm0.10$, and Telecom 8B scores $83.83\pm0.14$. At 4B, task arithmetic at $\lambda=0.75$ scores $71.0\pm0.2$ over three evaluations. The reported spreads are run-to-run quantities, not bootstrap confidence intervals. Complete available aggregate sweeps are in Tables~\ref{tab:ta_sweep} and \ref{tab:telecom_budget}.

\subsection{Olmo 3 RL-Zero}

\label{app:olmo}

\begin{table}[!htbp]
\centering\small
\setlength{\tabcolsep}{3pt}
\begin{tabular}{@{}lrrrrrrrr@{}}
\toprule
Model & HE+ & MBPP+ & LCB & IFEval & IFBench & AIME24 & AIME25 & AMC \\
\midrule
Base & 28.4 & 29.8 & 5.4 & 28.7 & 17.2 & 20.4 & 17.5 & 43.1 \\
Experts (own) & -- & -- & -- & -- & -- & -- & -- & -- \\
Mix (joint RL)$^\dagger$ & 64.4 & 58.7 & 18.8 & 32.6 & 23.0 & 30.6 & 29.0 & 62.7 \\
Average & 61.3 & 62.8 & 13.1 & 50.3 & 27.1 & 37.1 & 32.1 & 71.5 \\
Plain sum & 44.3 & 48.5 & 8.5 & 71.4 & 42.1 & 25.2 & 26.7 & 61.4 \\
Random 3\% & 44.9 & 49.8 & 9.2 & 70.9 & 42.7 & 30.6 & 26.9 & 64.5 \\
DARE & 45.5 & 49.9 & 8.3 & 71.2 & 41.7 & 22.1 & 27.9 & 62.1 \\
TIES & 62.1 & 62.1 & 13.4 & 54.9 & 31.2 & 43.8 & 33.3 & 73.9 \\
TA 0.5 & 60.8 & 61.6 & 14.4 & 59.4 & 35.3 & 42.1 & 33.3 & 73.8 \\
TA 0.625 & 56.2 & 57.4 & 17.3 & 61.4 & 39.8 & 41.0 & 33.8 & 75.0 \\
TA 0.75 & 49.6 & 54.1 & 18.0 & 65.7 & 43.2 & 40.0 & 32.3 & 74.7 \\
\textbf{Fisher mask} & 53.6 & 54.3 & 17.5 & 67.7 & 43.8 & 43.1 & 34.0 & 74.1 \\
\bottomrule
\end{tabular}
\caption{Olmo 3 RL-Zero benchmark accuracy (\%). $^\dagger$Mix is the public joint-training checkpoint; see Appendix~\ref{app:setup} for inference details.}
\label{tab:olmo_details}
\end{table}

\begin{table}[!htbp]
\centering\small
\setlength{\tabcolsep}{3pt}
\begin{tabular}{@{}lrrrr@{}}
\toprule
Model & Code & Math & IF & Mean \\
\midrule
Base & 21.2 & 27.0 & 22.9 & 23.7 \\
Experts (own) & 47.9 & 50.2 & 57.8 & 52.0 \\
Mix (joint RL)$^\dagger$ & 47.3 & 40.7 & 27.8 & 38.6 \\
Average & 45.7 & 46.9 & 38.7 & 43.8 \\
Plain sum & 33.7 & 37.7 & 56.8 & 42.8 \\
Random 3\% & 34.7 & 40.7 & 56.8 & 44.0 \\
DARE & 34.5 & 37.4 & 56.4 & 42.8 \\
TIES & 45.9 & 50.3 & 43.1 & 46.4 \\
TA 0.5 & 45.6 & 49.7 & 47.4 & 47.6 \\
TA 0.625 & 43.6 & 49.9 & 50.6 & 48.1 \\
TA 0.75 & 40.6 & 49.0 & 54.4 & 48.0 \\
\textbf{Fisher mask} & 41.8 & 50.4 & 55.7 & \textbf{49.3} \\
\bottomrule
\end{tabular}
\caption{Olmo 3 domain means (\%). Code averages HE+, MBPP+, and LCB; Math averages AIME24, AIME25, and AMC; IF averages IFEval and IFBench. Mean weights domains equally. Experts (own) refers to separate specialists, not a merged model. $^\dagger$Joint-training reference.}
\label{tab:olmo_domains}
\end{table}

\begin{table}[!htbp]
\centering\small
\begin{tabular}{@{}lr@{}}
\toprule
Paired difference in Olmo domain mean (points) & Difference [95\% interval] \\
\midrule
Mask $-$ average ($\lambda=1/3$) & $+5.5$ [$+4.1,+6.9$] \\
Average $-$ plain sum & $+1.0$ [$-0.7,+2.8$] \\
Mask $-$ plain sum & $+6.6$ [$+5.2,+8.0$] \\
Mask $-$ scaled sum ($\lambda=0.75$) & $+1.3$ [$+0.5,+2.1$] \\
Mask $-$ scaled sum ($\lambda=0.625$) & $+1.3$ [$+0.3,+2.3$] \\
Mask $-$ scaled sum ($\lambda=0.5$) & $+1.7$ [$+0.5,+2.9$] \\
Mask $-$ random 3\% & $+5.3$ [$+4.1,+6.6$] \\
TIES $-$ plain sum & $+3.7$ [$+1.9,+5.5$] \\
Mask $-$ TIES & $+2.9$ [$+1.6,+4.3$] \\
Plain sum $-$ Mix & $+4.1$ [$+2.3,+5.9$] \\
Mask $-$ Mix & $+10.7$ [$+9.1,+12.4$] \\
Scaled sum $-$ plain sum & $+5.3$ [$+3.9,+6.7$] \\
\bottomrule
\end{tabular}
\caption{Paired Olmo 3 accuracy differences with domain-equal bootstrap intervals.}
\label{tab:olmo_pairs}
\end{table}

The mask improves math and code by 12.7 and 8.1 points over full addition, while instruction following decreases by 1.1 points. Averaging retains code and math but substantially attenuates instruction following (38.7 versus 56.8 for addition and 55.7 for reversion). Reversion exceeds averaging by 5.5 points in the domain mean, although it trails averaging on code. TIES attains lower drift but substantially lower instruction-following accuracy than reversion; DARE has the same rounded aggregate accuracy and drift as addition. Joint Mix scores higher on code than reversion (47.3 versus 41.8) but lower on math and instruction following. Response lengths are reported in Appendix~\ref{app:behavior}.

\clearpage
\section{Local analytical framework}
\label{app:analysis}

\subsection{First-order reward changes}
Let $J_i(\theta)=\mathbb E_{x\sim\mathcal D_i,y\sim\pi_\theta(\cdot\mid x)}[r_i(x,y)]$ be the expected reward on domain $i$. Assuming differentiability near $\theta_0$, Taylor expansion gives
\begin{equation}
J_i(\theta_0+\Delta)-J_i(\theta_0)=g_i^\top\Delta+O(\|\Delta\|_2^2),\qquad g_i=\nabla J_i(\theta_0),
\end{equation}
where the quadratic remainder assumes a locally bounded Hessian. Substituting $\Delta=\lambda D$ with $D=\sum_j\Delta_j$ separates the first-order own-domain contribution $\lambda g_i^\top\Delta_i$ from cross-domain contributions $\lambda\sum_{j\ne i}g_i^\top\Delta_j$. Averaging attenuates both by $1/M$ relative to addition. The cross-domain terms need not be positive, and near-orthogonality of expert updates does not by itself constrain them, since $g_i$ need not align with $\Delta_i$.

\subsection{Second-order drift and the Fisher}
For fixed prompt distribution $\mathcal P$, write
\begin{equation}
K(\Delta)=\mathbb E_{x\sim\mathcal P,y\sim\pi_{\theta_0}}\left[\log\pi_{\theta_0}(y\mid x)-\log\pi_{\theta_0+\Delta}(y\mid x)\right].
\end{equation}
Assume common support, sufficient smoothness, and interchange of differentiation and expectation. Since the base distribution is fixed and normalized, the expected score vanishes:
\begin{equation}
\mathbb E_{y\sim\pi_{\theta_0}(\cdot\mid x)}[\nabla_\theta\log\pi_{\theta_0}(y\mid x)]=\nabla_\theta\sum_y\pi_{\theta}(y\mid x)\big|_{\theta=\theta_0}=0.
\end{equation}
Differentiating normalization twice gives the information identity
\begin{equation}
-\mathbb E[\nabla_\theta^2\log\pi_{\theta_0}(y\mid x)]=\mathbb E[\nabla_\theta\log\pi_{\theta_0}(y\mid x)\nabla_\theta\log\pi_{\theta_0}(y\mid x)^\top]=F,
\end{equation}
where the expectation includes $x\sim\mathcal P$. Thus $K(0)=0$, $\nabla K(0)=0$ and $\nabla^2 K(0)=F$. The local expansion is $K(\Delta)=\tfrac12\Delta^\top F\Delta+o(\|\Delta\|_2^2)$. In particular,
\begin{equation}
\tfrac12 D^\top FD=\tfrac12\sum_j\Delta_j^\top F\Delta_j+\sum_{i<j}\Delta_i^\top F\Delta_j.
\end{equation}
The cross terms are Fisher-weighted inner products, not Euclidean inner products. Their sum determines whether the quadratic approximation predicts excess drift. At finite update sizes, measured excess also includes terms beyond the local expansion. Along the fixed direction $D$, the same expansion gives $K(\lambda D)\simeq\lambda^2 D^\top FD/2$.

The full Fisher here is defined for the sequence distribution on $\mathcal P$. Our measured token-mean KL uses sampled prefixes and length normalization, while our practical diagonal sensitivity score additionally uses domain prompts and squared length-normalized answer gradients. Neither is assumed to recover the theoretical sequence-level Fisher exactly (Appendices~\ref{app:setup} and \ref{app:reversion}).

\clearpage
\section{Compounded drift and weight-space geometry}
\label{app:drift}

\begin{table}[!htbp]
\centering\small
\begin{tabular}{@{}lrrrr@{}}
\toprule
Suite & $\sum_iK(\Delta_i)$ & $K(\sum_i\Delta_i)$ & Interaction & Ratio\\
\midrule
Fusion 4B & 0.0156 & 0.0307 & 0.0151 & 1.97\\
Telecom 4B & 0.0876 & 0.1061 & 0.0185 & 1.21\\
Olmo 3 RL-Zero 7B & 0.107 & 0.194 & 0.087 & 1.81\\
\bottomrule
\end{tabular}
\caption{Token-mean KL (nats/token). The interaction is merged KL minus the sum of expert KLs, rather than a directly computed diagonal-Fisher cross term.}
\label{tab:drift}
\end{table}

Define the measured excess $I=K(D)-\sum_jK(\Delta_j)$. All three measured full merges have positive excess (Table~\ref{tab:drift}). In Euclidean parameter space,
\begin{equation}
\|D\|_2^2=\sum_j\|\Delta_j\|_2^2+2\sum_{i<j}\Delta_i^\top\Delta_j.
\end{equation}
The cross term accounts for approximately 1.3\% of the squared summed-update norm on LLM-Fusion and 1.68\% on Olmo; Olmo pairwise parameter cosines range from 0.001 to 0.018. Yet the measured KL ratios are 1.97 and 1.81. The practical diagonal proxy predicts only an approximately 1.06-fold ratio on LLM-Fusion. This discrepancy is consistent with omitted cross-coordinate interactions, finite-update effects, and limitations of the sensitivity estimator.

\subsection{Effect of reversion on excess drift}

The interaction can also be measured after applying the same shared mask to each expert. Write $I=K(\sum_i\Delta_i)-\sum_i K(\Delta_i)$, with masked updates substituted when appropriate. Table~\ref{tab:interaction} shows that reversion reduces both components of drift. The interaction reduction is especially large on Fusion; on telecom most of the KL saving comes from the experts' individual drifts.

\begin{table}[!htbp]
\centering\small
\begin{tabular}{@{}llrrr@{}}
\toprule
Suite & Component & Plain sum & Masked sum & Reduction \\
\midrule
Fusion 4B & Experts' own KL, $\sum_i K(\Delta_i)$ & 0.0156 & 0.0072 & 54\% \\
& Interaction, $I$ & 0.0151 & 0.0052 & 66\% \\
& Total KL & 0.0307 & 0.0124 & 60\% \\
\midrule
Telecom 4B & Experts' own KL, $\sum_i K(\Delta_i)$ & 0.0876 & 0.0254 & 71\% \\
& Interaction, $I$ & 0.0185 & 0.0135 & 27\% \\
& Total KL & 0.1061 & 0.0388 & 63\% \\
\bottomrule
\end{tabular}
\caption{Measured decomposition of token-mean KL on general prompts before and after applying the common sensitive-weight mask. Interaction is obtained by subtraction, using expert and merged models evaluated under the same KL protocol. Totals may differ by 0.0001 owing to rounding.}
\label{tab:interaction}
\end{table}

\subsection{Departure from quadratic scaling}

The local quadratic model predicts a KL ratio of $0.75^2=0.5625$ at scale $0.75$ relative to addition. The corresponding measured ratios are $0.0142/0.0307\simeq0.46$ on LLM-Fusion, $0.0562/0.1061\simeq0.53$ on Telecom 4B, and $0.1334/0.3117\simeq0.43$ on Telecom 8B. Over measured ranges in these settings, local scaling exponents of approximately 2.2--3.0 were reported. The ratio and exponent diagnostics concern radial scaling of a fixed direction, whereas excess drift concerns combining different directions. Neither establishes the other. See Appendix~\ref{app:scaling} for the measured sweeps.

\clearpage
\section{Pairwise addition and subtraction}
\label{app:pairwise}

To examine the sign structure of excess drift, we measure each expert pair under both addition and subtraction. For each pair $(i,j)$, define
\begin{align}
I_+&=K(\Delta_i+\Delta_j)-K(\Delta_i)-K(\Delta_j),\\
I_-&=K(\Delta_i-\Delta_j)-K(\Delta_i)-K(-\Delta_j),\\
C_{ij}&=I_+-I_-.
\end{align}
On Olmo, subtraction averages the excess from both difference orders; on LLM-Fusion, we use one order ($i<j$). All measurements use the token-mean KL protocol on the same 805 general prompts. Under a purely quadratic model, $I_+=\Delta_i^\top F\Delta_j=-I_-$, so $C_{ij}/2$ recovers the Fisher cross term. The complementary component $(I_++I_-)/2$ would vanish. At finite update sizes, these contrasts characterize sign dependence but need not isolate particular Taylor terms.

\begin{table}[!htbp]
\centering\small
\setlength{\tabcolsep}{4pt}
\begin{tabular}{@{}llrrr@{}}
\toprule
Suite & Expert pair & $I_+$ & $I_-$ & $C_{ij}$ [95\% CI] \\
\midrule
Olmo & Math--code & +0.0334 & $-0.0184$ & +0.0518 [0.0478, 0.0559] \\
& Math--IF & +0.0202 & $-0.0094$ & +0.0296 [0.0272, 0.0321] \\
& Code--IF & +0.0313 & $-0.0276$ & +0.0589 [0.0540, 0.0642] \\
\midrule
Fusion & Math--code & +0.0016 & $-0.0001$ & +0.0017 [0.0010, 0.0026] \\
& Math--IF & +0.0031 & +0.0026 & +0.0005 [0.0001, 0.0008] \\
& Math--science & +0.0039 & $-0.0006$ & +0.0045 [0.0026, 0.0070] \\
& Math--agent & +0.0011 & +0.0007 & +0.0003 [0.0001, 0.0005] \\
& Code--IF & +0.0005 & +0.0014 & $-0.0009$ [$-0.0010,-0.0008$] \\
& Code--science & +0.0009 & +0.0000 & +0.0009 [0.0008, 0.0010] \\
& Code--agent & +0.0001 & $-0.0000$ & +0.0001 [0.0000, 0.0002] \\
& IF--science & +0.0025 & +0.0021 & +0.0004 [0.0002, 0.0006] \\
& IF--agent & +0.0010 & +0.0013 & $-0.0003$ [$-0.0004,-0.0002$] \\
& Science--agent & +0.0010 & +0.0003 & +0.0007 [0.0007, 0.0008] \\
\bottomrule
\end{tabular}
\caption{Pairwise excess KL and sign contrast. Confidence intervals for $C_{ij}$ use prompt-clustered bootstrap with 10,000 resamples; entries are rounded. Adding pairs raises drift beyond the sum of their individual forward KLs in all 13 cases, but subtracting a direction need not invert the effect.}
\label{tab:pairwise_detail}
\end{table}

All 13 measured addition pairs have positive excess drift. Summed pairwise excess accounts for approximately 98\% of full-merge excess on Olmo and 104\% on LLM-Fusion (using unrounded measurements). On Olmo, the mean sign contrast divided by two is 0.0234, about 83\% of mean addition excess; on LLM-Fusion it is approximately 0.0004, about 25\%. Reverse individual updates on Olmo have substantially different KL from their forward directions, whereas the corresponding KL values are similar on LLM-Fusion. The Olmo sign pattern is more consistent with the quadratic picture, while positive subtraction excess for several LLM-Fusion pairs indicates that the quadratic approximation is insufficient.

\clearpage
\section{Uniform scaling sweeps}
\label{app:scaling}
\label{app:fusion_scale}

We select the accuracy-best tested task-arithmetic coefficient retrospectively on each evaluation suite. This gives $\lambda=0.75$ for both telecom sizes, $0.9$ for LLM-Fusion, and $0.625$ for Olmo. For TIES, we use density 0.5 on LLM-Fusion and telecom. DARE uses a drop probability of 0.9 per expert, rescales the surviving entries by 10, and adds the resulting updates at full scale (seed 0). The main-text accuracy--drift figure uses only configurations with both measurements. Dashes denote unavailable measurements.

\subsection{LLM-Fusion}

\begin{table}[!htbp]
\centering\small
\begin{tabular}{@{}lrr@{}}
\toprule
Task-arithmetic scale $\lambda$ & Mean8 accuracy (\%) & KL(base $\|$ merge) \\
\midrule
0.10 & -- & 0.0006 \\
0.20 (average) & 58.1 & 0.0009 \\
0.30 & -- & 0.0014 \\
0.40 & -- & 0.0026 \\
0.50 & 62.3 & 0.0047 \\
0.60 & -- & 0.0076 \\
0.70 & -- & 0.0117 \\
0.75 & 65.0 & 0.0142 \\
0.80 & -- & 0.0169 \\
0.90 & \textbf{66.2} & 0.0233 \\
1.00 (plain sum) & 65.5 & 0.0307 \\
1.10 & -- & 0.0389 \\
1.20 & -- & 0.0479 \\
1.25 & 64.7 & 0.0527 \\
1.40 & -- & 0.0683 \\
1.50 & -- & 0.0796 \\
\bottomrule
\end{tabular}
\caption{LLM-Fusion scalar-scaling sweep: mean8 scores where evaluated and token-mean KL at the 16 tested scales. Dashes indicate scales with KL but no reported accuracy. The highest tested scalar-merge mean8 is at $\lambda=0.9$; the fixed 3\% Fisher mask achieves mean8 65.5 at KL 0.0124 (Figure~\ref{fig:accuracy_drift}).}
\label{tab:fusion_scale}
\end{table}

\subsection{Telecom}

\begin{table}[!htbp]
\centering\small
\setlength{\tabcolsep}{5pt}
\begin{tabular}{@{}lrrrr@{}}
\toprule
& \multicolumn{2}{c}{Telecom 4B} & \multicolumn{2}{c}{Telecom 8B}\\
\cmidrule(lr){2-3}\cmidrule(l){4-5}
Scale $\lambda$ & Avg3 & KL & Avg3 & KL\\
\midrule
0.33 & 58.2 & 0.0070 & 66.6 & 0.0109\\
0.50 & 65.4 & 0.0208 & 76.7 & 0.0387\\
0.66--0.67 & 69.9 & 0.0426 & 79.7 & 0.0932\\
0.75 & \textbf{71.0} & 0.0562 & \textbf{79.8} & 0.1334\\
0.85--0.87 & 69.7 & -- & 77.2 & --\\
1.00 (plain sum) & 67.1 & 0.1061 & 71.7 & 0.3117\\
1.25 & 59.9 & 0.1665 & 55.4 & 0.5715\\
\bottomrule
\end{tabular}
\caption{Telecom task-arithmetic sweep. Accuracy (avg3, \%) and token-mean base-to-merge KL are paired measurements except for the intermediate 0.85--0.87 scales, where KL has not been measured. The accuracy--KL figure omits those unpaired points. The default unscaled Fisher mask scores 75.2 at KL 0.0388 (4B) and 83.8 at KL 0.0624 (8B).}
\label{tab:ta_sweep}
\end{table}

\subsection{Olmo 3}

\begin{table}[!htbp]
\centering\small
\begin{tabular}{@{}lr@{}}
\toprule
Olmo model & $\mathrm{KL}(\mathrm{base}\|\mathrm{model})$ \\
\midrule
Math expert & 0.019 \\
Code expert & 0.034 \\
IF expert & 0.054 \\
Average (TA $\lambda=1/3$) & 0.0163 \\
Plain sum & 0.194 \\
Random 3\% & 0.178 \\
Scaled sum 0.5 & 0.0384 \\
Scaled sum 0.625 & 0.0620 \\
Scaled sum 0.75 & 0.0944 \\
TIES & 0.0222 \\
DARE & 0.194 \\
Selective reversion & 0.0754 \\
\bottomrule
\end{tabular}
\caption{Olmo 3 forward KL on 805 general prompts (nats/token), evaluated in fp32.}
\label{tab:olmo_kl}
\end{table}

The corresponding domain accuracies appear in Tables~\ref{tab:olmo_details} and \ref{tab:olmo_domains}.

\clearpage
\section{Drift concentration and shared sensitivity}
\label{app:concentration}
\label{app:fisher}

\subsection{Concentration of estimated and measured drift}

We rank coordinates by decreasing practical sensitivity $\widehat f_c$ and accumulate squared-update mass relative to $\|D\|_2^2$. The estimated drift share of a prefix $S$ is $\sum_{c\in S}\widehat f_c\delta_c^2/\sum_c\widehat f_c\delta_c^2$. Across the four settings, the first 0.25\% of squared-update mass captures 57--80\% of estimated drift; near the 3\% mass regime the shares are substantially larger (Table~\ref{tab:concentration} in the main text reports the realized budgets and corresponding estimates). These are diagonal-surrogate quantities, not measured KL reductions. Table~\ref{tab:concentration_sweep} reports the estimated shares over a range of budgets.

\begin{table}[!htbp]
\centering\small
\setlength{\tabcolsep}{4pt}
\begin{tabular}{@{}lrrrrr@{}}
\toprule
Budget (\%) & Telecom 4B & Telecom 8B & LLM-Fusion & Olmo 3 & Scaling \\
\midrule
0.25 & 68.5 & 80.1 & 63.3 & 56.9 & 9.8 \\
0.50 & 71.6 & 81.8 & 67.0 & 59.9 & 13.6 \\
1.00 & 74.7 & 83.6 & 70.8 & 63.3 & 19.0 \\
1.50 & 76.5 & 84.8 & 73.2 & 65.5 & 23.0 \\
2.00 & 77.9 & 85.6 & 75.0 & 67.2 & 26.3 \\
3.00 & 80.0 & 86.9 & 77.6 & 69.8 & 31.6 \\
4.00 & 81.6 & 87.9 & 79.6 & 71.8 & 36.0 \\
6.00 & 84.0 & 89.4 & 82.4 & 74.9 & 43.0 \\
8.00 & 85.8 & 90.6 & 84.5 & 77.3 & 48.6 \\
10.00 & 87.2 & 91.5 & 86.2 & 79.3 & 53.3 \\
\bottomrule
\end{tabular}
\caption{Estimated drift reduction (\%) as a function of squared-update-mass budget. Scaling is evaluated at equal squared displacement.}
\label{tab:concentration_sweep}
\end{table}

To test concentration beyond the surrogate, we rank each tested individual expert's coordinates by sensitivity and divide its update into five groups of approximately equal squared-update mass. Each group is reverted separately, using the other groups at full strength. Let $B_b$ denote group $b$ and $\Delta_i^{(-b)}$ the update with that group reverted. The plotted share is
\begin{equation}
\frac{K(\Delta_i)-K(\Delta_i^{(-b)})}{\sum_{k=1}^5[K(\Delta_i)-K(\Delta_i^{(-k)})]}.
\end{equation}
For these single-expert experiments, KL is evaluated on the Fisher-sampling prompts rather than the common general-prompt reference set. The denominator is the sum of separate measured reductions, not the original expert's drift. Cross-group interactions mean that this is not an additive decomposition of KL.

\begin{table}[!htbp]
\centering\small
\begin{tabular}{@{}lrr@{}}
\toprule
Expert & Top Fisher bin's drift share & Drift per unit of update, top 3\% \\
\midrule
Telecom DataCom & 54\% & 7.9$\times$\\
Fusion instruction following & 63\% & 8.3$\times$\\
Fusion science & 57\% & 11.3$\times$\\
\bottomrule
\end{tabular}
\caption{Expert-level sensitivity ablations. Five bins are formed in descending Fisher order, each containing one fifth of the expert's squared-update mass. The middle column gives the highest-Fisher bin's fraction of the sum of drift removed across five single-bin ablations on the Fisher-sampling prompts. The last column reports drift removed per unit squared-update mass by reverting each expert's top-sensitive 3\% of coordinates. These ablations use Fisher-sampling prompts and individual-expert interventions, unlike the common-mask general-prompt KL measurements in Table~\ref{tab:dose}.}
\label{tab:fisher_bins}
\end{table}

\begin{table}[!htbp]
\centering\small
\begin{tabular}{@{}lrrrrr@{}}
\toprule
Expert & Bin 1 & Bin 2 & Bin 3 & Bin 4 & Bin 5 \\
\midrule
Telecom DataCom & .142 & .057 & .036 & .019 & .008 \\
Fusion IF & .1071 & .0366 & .0182 & .0062 & .0015 \\
Fusion science & .0088 & .0027 & .0019 & .0013 & .0007 \\
\bottomrule
\end{tabular}
\caption{Measured drift reductions for the five separate bin reversions underlying Figure~\ref{fig:drift_concentrates}. Bin 1 is the most sensitive. Values are in the single-expert test KL units.}
\label{tab:bin_reductions}
\end{table}

\subsection{Shared sensitive coordinates}

\label{app:shared_sensitivity}

We compare sensitive sets obtained from each domain independently with a common set obtained from pooled domain sensitivities. For a domain-specific set $S_j$ and common set $S$, the overlap is $|S_j\cap S|/|S_j|$. A uniformly sampled set of the same size as $S$ has expected overlap $|S|/P$, where $P$ is the number of coordinates. The reported overlap exceeds this chance baseline substantially (Table~\ref{tab:overlap}). The common set is about half the union of the domain-specific sets. The overlap diagnostics are distinct from the operational merging budget.

\begin{table}[!htbp]
\centering\small
\begin{tabular}{@{}lrrrr@{}}
\toprule
Suite & CloudCore & DataCom & TeleLogs & Chance overlap\\
\midrule
Telecom 4B & 85\% & 81\% & 91\% & 2.93\%\\
Telecom 8B & 69\% & 91\% & $\sim$100\% & 0.80\%\\
\bottomrule
\end{tabular}
\caption{Fraction of each domain's sensitive set contained in the shared set. Percentages are approximate. The common set is about half the union of domain-specific sensitive sets. Against the displayed chance baselines, the rounded overlaps imply approximately 28--31-fold enrichment at 4B and 86--125-fold at 8B.}
\label{tab:overlap}
\end{table}

We next apply the operational common mask to individual expert updates and evaluate their drift on the common general-prompt reference set. The realized fraction of each expert's own squared-update mass removed need not equal the budget on the combined update. Table~\ref{tab:dose} reports these fractions and the remaining KL. The common mask removes 38--78\% of individual expert drift across the reported experts.

\begin{table}[!htbp]
\centering\small
\begin{tabular}{@{}llrr@{}}
\toprule
Suite & Expert & Removed $\|\Delta_i\|^2$ (\%) & Remaining KL / expert KL\\
\midrule
Fusion & Math & 3.12 & 0.47\\
& Science & 2.75 & 0.50\\
& Code & 3.21 & 0.62\\
& Instruction following & 3.00 & 0.39\\
& Agent & 2.76 & 0.56\\
Telecom 4B & CloudCore & 3.08 & 0.222\\
& DataCom & 3.19 & 0.296\\
& TeleLogs & 3.20 & 0.377\\
\bottomrule
\end{tabular}
\caption{Per-expert effect of the shared sensitive-weight mask. The right-hand column is masked KL divided by the unmasked expert KL. These measured ratios imply a KL reduction of 38--78\%, depending on the expert.}
\label{tab:dose}
\end{table}

Sensitive coordinates can also carry specialist capabilities. Table~\ref{tab:single_reward} reports the own-domain accuracy changes from these expert-specific interventions, including the larger change for instruction following. These interventions use the individual expert sensitivity-test prompts.

\begin{table}[!htbp]
\centering\small
\begin{tabular}{@{}lrrr@{}}
\toprule
Expert & Mass removed & Drift removed & Own-domain score change \\
\midrule
Telecom DataCom & 2.67\% & 0.055 & $-0.65$ [$-1.3,-0.1$] \\
Fusion instruction following & 4.32\% & 0.0605 & $-9.00$ [$-12.7,-5.3$] \\
Fusion science & 3.51\% & 0.0061 & Not resolved \\
\bottomrule
\end{tabular}
\caption{Reward and drift from reverting each expert's own top-Fisher-sensitive coordinates, measured on the single-expert sensitivity-test prompts. The removed squared-update fraction differs across experts. Drift reductions are in the corresponding test's KL units, not the general-prompt token-mean KL used for the main merged models. Own-domain score changes are in accuracy points; science showed no resolved accuracy change. These interventions are distinct from the common mask used for merging.}
\label{tab:single_reward}
\end{table}

\subsection{Distribution across parameter classes}

The common mask is selected coordinatewise from the pooled sensitivity, without using module identities. Table~\ref{tab:module_breakdown} reports the resulting distribution. Attention and MLP parameters together account for more than 98\% of the removed squared-update mass in both suites. 

\begin{table}[!htbp]
\centering\small
\begin{tabular}{@{}lrrrrr@{}}
\toprule
& Share of & \multicolumn{2}{c}{Share of selected coordinates} & \multicolumn{2}{c}{Share of removed mass}\\
Parameter class & all coords (\%) & Fusion (\%) & Telecom (\%) & Fusion (\%) & Telecom (\%)\\
\midrule
Attention & 23.5 & 51.4 & 56.5 & 51.9 & 57.3\\
MLP & 66.9 & 46.6 & 41.0 & 46.8 & 40.7\\
Embeddings & 9.7 & 1.8 & 2.4 & 1.2 & 1.9\\
Normalization & 0.005 & 0.13 & 0.10 & 0.13 & 0.11\\
\bottomrule
\end{tabular}
\caption{Distribution of the shared Fisher-selected mask across module classes. Shares of selected coordinates and removed squared-update mass are expressed relative to the complete mask in each suite; entries are rounded. The mask is chosen independently of module identity.}
\label{tab:module_breakdown}
\end{table}

\clearpage
\section{Selective reversion: derivation and implementation}
\label{app:reversion}
\label{app:estimator}

\subsection{Constrained selection under the diagonal approximation}

Let $z_c\in\{0,1\}$ indicate whether coordinate $c$ of $D$ is reverted, so that $r_c=z_c\delta_c$ and $m_c=1-z_c$. Under the diagonal approximation, minimizing remaining drift is equivalent to maximizing the estimated reduction:
\begin{equation}
\max_{z_c\in\{0,1\}}\frac12\sum_c z_c f_c\delta_c^2\qquad\text{subject to}\qquad\sum_c z_c\delta_c^2\leq\varepsilon\|D\|_2^2.
\label{eq:mask_knapsack}
\end{equation}
This is a binary knapsack problem. In its fractional relaxation ($0\leq z_c\leq1$ in the linear selection objective), the value per unit cost is $f_c/2$ for nonzero $\delta_c$. If a lower-ratio coordinate receives positive mass while a higher-ratio coordinate is not exhausted, exchanging an equal amount of mass cannot decrease the objective. Descending sensitivity is therefore an optimal fractional ordering. The fractional selection variable denotes a fraction of the item cost and value, not a continuously shrunk parameter coordinate. The binary implementation takes the longest ranked prefix within the budget; it need not solve the binary knapsack exactly. With a fixed tie ordering, the greedy fractional solution differs from this prefix by at most one partially selected positive-cost boundary coordinate. Zero-update coordinates have no cost or value and do not affect the merge. The implemented masks agree with the greedy prefix at Jaccard similarity 1.000 for telecom and LLM-Fusion and 0.9996 for Olmo using a rebuilt sensitivity map.

The mass constraint bounds the distance from the full sum, not actual skill loss. Under a locally linear reward model with bounded gradient, Cauchy--Schwarz gives $|g_i^\top r|\leq\|g_i\|_2\sqrt\varepsilon\|D\|_2$. This is a first-order bound rather than a guarantee of finite-update reward retention.

\paragraph{Equal-displacement comparison.}
Let $\varepsilon_{\mathrm{real}}=\sum_{c\in S}\delta_c^2/\|D\|_2^2$ be the realized removed fraction for nonzero $D$. Uniform scaling changes the full sum by $(1-\lambda)D$. Matching squared displacement gives $(1-\lambda)^2=\varepsilon_{\mathrm{real}}$, hence $\lambda=1-\sqrt{\varepsilon_{\mathrm{real}}}$ for attenuation. Under the diagonal quadratic model with positive total estimated drift, scaling removes fraction $1-\lambda^2=2\sqrt{\varepsilon_{\mathrm{real}}}-\varepsilon_{\mathrm{real}}$. Reversion removes the fraction $R(\varepsilon_{\mathrm{real}})$ defined in Eq.~\eqref{eq:concentration_ratio}. The strict inequality in Eq.~\eqref{eq:concentration_criterion} follows directly. The criterion compares the realized mass, not an unsaturated budget ceiling.

\paragraph{Curvature beyond the diagonal.}

The full quadratic model couples selected coordinates $S$ to the retained coordinates $T$:
\[
2K(D)\simeq D_S^\top F_{SS}D_S
+2D_S^\top F_{ST}D_T
+D_T^\top F_{TT}D_T.
\]
Reverting $S$ changes both the within-$S$ contribution and the cross-block term. The diagonal ranking does not estimate the latter; we evaluate the final model using measured KL.

\subsection{Base-sampled sensitivity estimator}

For each domain $j$, we sample $N=512$ answers from the base policy with temperature 1 and top-$p=1$. For answer $a$ of length $T_{ja}$, define
\begin{equation}
\ell_{ja}(\theta)=\frac{1}{T_{ja}}\sum_{t=1}^{T_{ja}}\log\pi_\theta(y_{ja,t}\mid x_{ja},y_{ja,<t}),\qquad h_{ja,c}=\left.\frac{\partial\ell_{ja}(\theta)}{\partial\theta_c}\right|_{\theta_0}.
\label{eq:answer_score}
\end{equation}
We average squared gradients separately within each domain and then sum over domains:
\begin{equation}
\widehat f_c=\sum_{j=1}^M\widehat f_{j,c},\qquad \widehat f_{j,c}=\frac1N\sum_{a=1}^N h_{ja,c}^2.
\label{eq:sampled_fisher}
\end{equation}
We take the mean of squared per-answer gradients, not the square of their mean. Olmo base-answer sampling is capped at 4,000 tokens; math responses often reach this cap.

The length normalization avoids giving longer responses disproportionate influence over the ranking. We use $\widehat f_c$ as a practical sensitivity score rather than an unbiased estimator of the theoretical Fisher diagonal $f_c=F_{cc}$. The final model is evaluated using measured KL.

\paragraph{Length-weighting ablation.}

We compare the estimator above with a length-weighted variant, $\widehat f_c^{\mathrm{weighted}}=\sum_j N^{-1}\sum_a T_{ja}h_{ja,c}^{\,2}$, which multiplies each answer's squared \emph{token-mean} gradient by its length. Both variants use the same base sampling and the same 3\% squared-update-mass budget on LLM-Fusion. Length weighting reduces token-mean predictive KL further (0.0104 versus 0.0124), while the difference in aggregate mean8 accuracy is not statistically resolved (64.93 versus 65.46; paired bootstrap interval includes zero). Nevertheless, equal-answer weighting better preserves judged chat behavior over three generation seeds: the length-weighted mask trails by 2.13 raw-win points (95\% CI [$-3.82,-0.47$]; paired prompt-clustered bootstrap). Thus lower predictive KL need not imply better behavioral preservation at comparable task accuracy; the weighting changes which coordinates are reverted. We use equal-answer weighting throughout the main results.

\subsection{Mask construction and computational cost}

For a threshold $\tau$, let
\begin{equation}
S(\tau)=\{c:\widehat f_c>\tau\},\qquad q(\tau)=\frac{\sum_{c\in S(\tau)}\delta_c^2}{\|D\|_2^2}.
\label{eq:mask_budget}
\end{equation}
The budget is always relative to the combined update, not imposed separately on each expert. The same binary mask is applied across experts, equivalently $\theta_{\mathrm{merge}}=\theta_0+m\odot D$ as in Eq.~\eqref{eq:fisher_merge} and Algorithm~\ref{alg:mask}. The surviving updates are not rescaled. Budget selection is described in Appendix~\ref{app:matched_displacement}. Each model recomputes its own sensitivity ranking.

Computing squared-gradient maps takes about 2--7 GPU-minutes per domain (roughly 21 GPU-minutes for five domains), excluding the time to generate the sampled answers. The merge itself takes minutes. A float32 diagonal array occupies approximately 16 GB for a 4B-parameter model; peak memory depends on the implementation.

\clearpage
\section{Budget selection and equal-displacement evaluation}
\label{app:matched_displacement}

\subsection{Telecom development and fixed-budget transfer}

\begin{table}[!htbp]
\centering\small
\setlength{\tabcolsep}{4.2pt}
\begin{tabular}{@{}lrrrrrr@{}}
\toprule
& \multicolumn{3}{c}{Telecom 4B} & \multicolumn{3}{c}{Telecom 8B}\\
\cmidrule(lr){2-4}\cmidrule(l){5-7}
Fisher mass cut & Weights (\%) & Avg3 & KL & Weights (\%) & Avg3 & KL\\
\midrule
0\% (plain sum) & 0 & 67.1 & 0.1061 & 0 & 71.7 & 0.3117\\
50\% & 0.007 & 69.3 & 0.0889 & -- & -- & --\\
70\% & 0.37 & 73.5 & 0.0593 & 0.033 & 77.2 & 0.1644\\
80\% & 2.9 & \textbf{75.2} & 0.0388 & 0.80 & 82.8 & 0.0892\\
85\% & -- & -- & -- & 3.1 & \textbf{83.8} & 0.0624\\
90\% & 14 & 74.8 & 0.0226 & 8.8 & 84.2 & 0.0432\\
\bottomrule
\end{tabular}
\caption{Telecom development sweep: accuracy and measured KL across pooled Fisher-mass thresholds. ``Weights'' denotes the fraction of coordinates masked, not the fraction of squared-update mass removed. Boldface marks the selected development points (3.19\% and 3.68\% squared summed-update mass). All configurations use the unscaled sum; dashes are unmeasured. }
\label{tab:telecom_budget}
\end{table}

On telecom, we explore thresholds on cumulative pooled sensitivity mass, defined as the sum of $\widehat f_c$ over a ranked prefix divided by $\sum_c\widehat f_c$. We choose the smaller interventions near the accuracy plateau rather than the lowest-drift configurations. Increasing the selected thresholds to 90\% changes accuracy from 75.2 to 74.8 on Telecom 4B and from 83.8 to 84.2 on Telecom 8B, while increasing the removed squared-update mass from 3.19\% to 15.2\% and from 3.68\% to 10.5\%, respectively. We therefore fix a simpler 3\% mass target for subsequent LLM-Fusion and Olmo evaluations, without accuracy-based budget retuning.

\subsection{Equal squared parameter displacement}

For each realized mask budget, we compare reversion with uniform scaling at $\lambda=1-\sqrt{\varepsilon_{\mathrm{real}}}$. This comparison holds squared displacement from full addition fixed and is distinct from selecting a scalar to maximize accuracy. The diagonal-surrogate and measured reductions are compared in Table~\ref{tab:concentration} in the main text. The approximation overpredicts reversion's measured drift reduction and underpredicts the measured scaling reduction in all four settings, but correctly predicts their ordering at these operating points.

\begin{table}[!htbp]
\centering\small
\begin{tabular}{@{}lrrrrr@{}}
\toprule
Suite & $\varepsilon$ (\%) & $\lambda$ & Scaling reduction (\%) & Reversion reduction (\%) & Acc. gain (pts.) \\
\midrule
Telecom 4B & 3.194 & 0.821 & 34.9 & \textbf{63.4} & $+4.5$ \\
Telecom 8B & 3.683 & 0.808 & 46.4 & \textbf{80.0} & $+4.4$ \\
LLM-Fusion & 2.991 & 0.827 & 39.4 & \textbf{59.6} & -- \\
Olmo 3 & 3.000 & 0.827 & 38.6 & \textbf{61.1} & -- \\
\bottomrule
\end{tabular}
\caption{Measured comparison at equal squared displacement. Accuracy gain is relative to the displacement-matched scalar; dashes denote unmeasured scores.}
\label{tab:matched_displacement}
\end{table}

At equal displacement, telecom reversion also improves accuracy from 70.7 to 75.2 (4B) and from 79.4 to 83.8 (8B).

\clearpage
\section{Coordinate-selection controls}
\label{app:controls}

We compare alternative selections at comparable squared-update-mass budgets, retaining all other updates at full strength. The diagonal-drift control ranks by $\widehat f_c\delta_c^2$ rather than $\widehat f_c$; the grafting-style control preferentially retains high-saliency expert edits; random reversion selects the same number of coordinates as the corresponding sensitivity-based mask (seed 7). Results are in Table~\ref{tab:controls}. Ranking by sensitivity alone gives the lowest reported KL among these controls in both settings, while retaining competitive accuracy.

\begin{table}[!htbp]
\centering\scriptsize
\setlength{\tabcolsep}{3.5pt}
\begin{tabular}{@{}lrrrrrr@{}}
\toprule
& \multicolumn{4}{c}{LLM-Fusion 4B} & \multicolumn{2}{c}{Telecom 4B}\\
\cmidrule(lr){2-5}\cmidrule(l){6-7}
Mask construction & Mean8 & IFBench & KL & Chat LC & Avg3 & KL\\
\midrule
\textbf{Shared Fisher (ours)} & 65.46 & 46.06 & 0.0124 & 48.39 & 75.17 & 0.0388\\
Diagonal drift ($\widehat f_c\delta_c^2$) & 65.69 & 45.75 & 0.0129 & 46.4 & 74.93 & 0.0415\\
Grafting-style & 66.01 & 48.85 & 0.0278 & 44.0 & 67.16 & 0.0957\\
Random (3\%) & 65.7 & 48.7 & 0.0293 & 42.4 & 67.6 & 0.1004\\
Plain sum & 65.50 & 49.40 & 0.0307 & 44.43 & 67.1 & 0.1061\\
\bottomrule
\end{tabular}
\caption{Alternative mask constructions at approximately 3\% removed squared-update mass of the summed update, with the surviving updates added at full scale ($\lambda=1$). Mean8, IFBench and avg3 are accuracy percentages; KL is token-mean divergence from the base on 805 general prompts. Chat LC is length-controlled win rate (\%) against the base on the same 805 prompts, from a single evaluation run; main-text chat comparisons pool three runs. Dashes denote unreported measurements.}
\label{tab:controls}
\end{table}

\begin{table}[!htbp]
\centering\small
\begin{tabular}{@{}lrrr@{}}
\toprule
Telecom 4B reversion rule & Removed $\|D\|^2$ (\%) & Avg3 (\%) & KL \\
\midrule
Plain sum (none) & 0 & 67.1 & 0.1061 \\
Largest magnitude, matched mass & 3.19 & 67.8 & 0.0985 \\
Largest magnitude, matched count & 20.7 & 69.3 & -- \\
\textbf{Shared base-Fisher mask} & \textbf{3.19} & \textbf{75.2} & \textbf{0.0388} \\
\bottomrule
\end{tabular}
\caption{Magnitude-based reversion controls on telecom 4B at full update scale. The matched-mass control removes the largest-magnitude entries until the same fraction of the summed update's squared mass as our Fisher mask is removed; matching the number of removed coordinates instead removes substantially more update mass. The latter control has no measured KL. Unlike full Model Breadcrumbs, these controls revert coordinates of the summed update rather than applying layer-wise, two-tailed masks to individual experts.}
\label{tab:magnitude_control}
\end{table}

The largest-magnitude matched-mass control removes the largest entries of $D$ until the removed mass matches the reversion budget. The matched-count variant instead removes the same number of coordinates and thus removes much more squared-update mass. Neither is a full implementation of Model Breadcrumbs \citep{davari2024breadcrumbs}, which applies layer-wise, two-tailed masks to individual updates. The length-weighting control is discussed in Appendix~\ref{app:reversion}.

\clearpage
\section{General behavior and generation diagnostics}
\label{app:behavior}

\subsection{Chat quality and drift}

We evaluate open-ended chat on 805 AlpacaEval prompts using GLM-5.3-Flash at temperature 0 to judge responses against the base model in both presentation orders. We report raw win rates and length-controlled (LC) win rates \citep{dubois2024lc}. Raw win assigns half a win to ties; the LC fit excludes ties. LLM-Fusion chat responses are generated at temperature 0.6, top-$p=0.95$, and a maximum of 8,192 tokens. The single-seed comparisons use seed 0. Figure~\ref{fig:kl_chat} in the main text uses the 13 merges listed in Table~\ref{tab:chat_scatter_data}, excluding separately trained models and leave-one-out merges. The reported Spearman correlation is $-0.885$ (prompt-bootstrap 95\% interval $[-0.956,-0.665]$, 10,000 resamples with the set of merges held fixed).

\begin{table}[!htbp]
\centering\small
\begin{tabular}{@{}lrrrr@{}}
\toprule
Merge & KL & Chat LC (\%) & Raw win (\%) & Ties (\%) \\
\midrule
Average & .0009 & 50.5 & 50.5 & -- \\
TA 0.5 & .0047 & 48.4 & 48.4 & -- \\
TA 0.75 & .0142 & 46.9 & 46.3 & -- \\
TA 0.9 & .0233 & 46.2 & 45.8 & -- \\
Addition & .0307 & 44.4 & 44.4 & 9.8 \\
TA 1.25 & .0527 & 37.1 & 38.5 & -- \\
TIES & .0029 & 51.1 & 50.9 & 18.5 \\
Grafting-style (40) & .0278 & 44.0 & 44.2 & -- \\
Fisher mask (5.7\%) & .0101 & 46.1 & 45.7 & -- \\
Diagonal-drift mask (3\%) & .0129 & 46.4 & 46.1 & -- \\
Random mask (5.7\%) & .0282 & 44.1 & 44.1 & -- \\
Random mask (3\%) & .0293 & 42.4 & 42.6 & -- \\
Selective reversion (3\%) & .0124 & 48.4 & 48.0 & 13.3 \\
\bottomrule
\end{tabular}
\caption{Chat scores and drift for the 13 LLM-Fusion merges in Figure~\ref{fig:kl_chat} (seed 0).}
\label{tab:chat_scatter_data}
\end{table}

\begin{table}[t]
\centering\small
\begin{tabular}{@{}lrrr@{}}
\toprule
LLM-Fusion model & Mean8 $\uparrow$ & KL $\downarrow$ & Chat LC $\uparrow$ \\
\midrule
Experts (own domains) & 63.6 & -- & -- \\
\midrule
Plain sum & 65.5 & 0.0307 & 44.4 \\
\textbf{Shared Fisher mask (3\%)} & 65.5 & 0.0124 & \textbf{48.4} \\
\midrule
Joint Mix RL$^\dagger$ & 62.3 & 0.0128 & 45.8 \\
MOPD$^\dagger$ & 63.3 & \textbf{0.0046} & 43.0 \\
\bottomrule
\end{tabular}
\caption{Domain accuracy, predictive drift, and general chat quality on LLM-Fusion. The experts row averages specialist scores on their own domains rather than evaluating a single consolidated model; hence KL and chat LC are omitted. Mean8 is the eight-benchmark accuracy (\%); KL is token-mean $\mathrm{KL}(\mathrm{base}\|\mathrm{model})$ on 805 base answers; chat LC is the seed-0 length-controlled AlpacaEval win rate (\%). $^\dagger$The published mean8 scores for Mix RL and MOPD are from Wu et al., whereas their KL and chat scores come from our evaluation. Trained models are excluded from the merge-only correlation in Figure~\ref{fig:kl_chat}.}
\label{tab:trained_chat}
\end{table}

\subsection{Paired chat comparisons}

The paired comparisons in Table~\ref{tab:chat_paired} use prompt-clustered bootstrap intervals. LLM-Fusion pools three generation seeds (786 prompt clusters for the comparison with the accuracy-best scalar), whereas telecom uses seed 0. The pooled LC values for reversion and the $0.9$ scalar are 44.9 and 42.5; their raw-win comparison has $p=0.014$.

\begin{table}[!htbp]
\centering\small
\setlength{\tabcolsep}{3pt}
\begin{tabular}{@{}lllr@{}}
\toprule
Setting & Reversion minus & Metric & Difference [95\% CI] \\
\midrule
Fusion & Addition & Raw & $+3.04$ [$+1.21,+4.85$] \\
& Random mask & Raw & $+3.43$ [$+1.62,+5.25$] \\
& TA 0.75 & Raw & $+0.92$ [$-0.80,+2.62$] \\
& TA 0.9 & Raw & $+2.21$ [$+0.50,+3.97$] \\
& TA 0.9 & LC & $+2.39$ [$+0.33,+4.46$] \\
Telecom 4B & Addition & Raw & $+7.9$ [$+4.7,+10.9$] \\
& TA 0.75 & Raw & $+3.8$ [$+0.8,+6.9$] \\
Telecom 8B & Addition & Raw & $+7.3$ [$+4.2,+10.5$] \\
& TA 0.75 & Raw & $+6.2$ [$+3.3,+9.3$] \\
\bottomrule
\end{tabular}
\caption{Paired chat-score differences in percentage points. Fusion pools three seeds; telecom uses seed 0.}
\label{tab:chat_paired}
\end{table}

The trained MOPD reference has lower KL than reversion but lower LC in the same seed-0 evaluation (Table~\ref{tab:trained_chat}). TIES also illustrates a trade-off: it attains higher LC and lower KL but lower specialist accuracy than reversion on LLM-Fusion. Thus drift is informative but not sufficient to characterize model quality.

\subsection{Response lengths on specialist tasks}

\begin{table}[!htbp]
\centering\small
\begin{tabular}{@{}lr@{}}
\toprule
Fusion model & Mean response length (tokens, eight benchmarks)\\
\midrule
Base & 3,256\\
Plain sum & 4,184\\
Sensitive-weight mask (3\%) & 3,768\\
Random mask (3\%) & 4,171\\
\bottomrule
\end{tabular}
\caption{Response lengths in the eight-benchmark evaluation. The plain sum increases mean length by approximately 28\% over the base, and the shared Fisher mask partly reverses that increase.}
\label{tab:lengths}
\end{table}

\begin{table}[ht]
\centering
\small
\setlength{\tabcolsep}{5pt}
\begin{tabular}{lrrrr}
\toprule
Olmo 3 RL-Zero model & Math & Code & IF & Overall \\
\midrule
Base & 7,660 & 3,081 & 5,977 & 5,572 \\
Math specialist & 9,431 & 3,417 & 5,816 & 6,221 \\
Code specialist & 8,176 & 5,439 & 4,313 & 5,976 \\
IF specialist & 34 & 54.7 & 72.8 & 53.8 \\
Mix (joint RL) & 10,723 & 5,672 & 5,583 & 7,326 \\
Average (TA $\lambda=1/3$) & 9,448 & 2,730 & 2,347 & 4,842 \\
Plain sum & 7,301 & 340 & 64 & 2,568 \\
TA ($\lambda=0.75$) & 8,125 & 1,536 & 276 & 3,312 \\
\textbf{Shared Fisher mask} & \textbf{8,944} & \textbf{1,768} & \textbf{370} & \textbf{3,694} \\
Random 3\% mask & 7,534 & 419 & 68 & 2,674 \\
DARE & 7,114 & 271 & 68 & 2,484 \\
TIES & 9,240 & 2,663 & 2,096 & 4,666 \\
\bottomrule
\end{tabular}
\caption{Mean generated tokens on Olmo 3 RL-Zero evaluation tasks, grouped into mathematics, code, and instruction following (IF). Overall is the unweighted mean of the three domain means (rounded); specialist overall means are computed from the displayed domain means. Lengths characterize generation behavior alongside the accuracy comparisons.}
\label{tab:olmo_lengths}
\end{table}

Full addition lengthens LLM-Fusion responses but sharply shortens Olmo responses; selective reversion partially mitigates both shifts. The Olmo average has the closest overall length to the base among the displayed merges (0.87 times base length); addition has 0.46 times base length. Reversion restores some code and instruction-following response length, unlike random masking or DARE.

\subsection{Out-of-domain evaluation under generation budgets}

\begin{table}[!htbp]
\centering\small
\begin{tabular}{@{}lrr@{}}
\toprule
Method & TeleLogs 5k (\%) & TeleLogs 8k (\%)\\
\midrule
Base & 32.6 & 40.4\\
Plain sum & 2.4 & 43.2\\
Scaled sum ($\lambda=0.75$) & 10.7 & 43.9\\
Sensitive-weight mask (3\%) & 16.0 & 44.1\\
Random mask (3\%) & -- & 45.9\\
TIES & 28.0 & --\\
\bottomrule
\end{tabular}
\caption{Out-of-domain TeleLogs accuracy on 864 problems under 5,000- and 8,000-token output limits.}
\label{tab:behavior}
\end{table}

We evaluate the LLM-Fusion merges on 864 TeleLogs problems outside their expert domains, with output caps of 5,000 and 8,000 tokens. At 5,000 tokens, the Wilson 95\% intervals are $[29.6,35.8]$ for the base, $[1.6,3.7]$ for addition, and $[13.7,18.6]$ for reversion. The large accuracy deficit of addition largely disappears at 8,000 tokens. This suggests that changes in generation behavior can affect out-of-domain performance under constrained generation budgets.

\end{document}